\documentclass[journal]{IEEEtai}

\usepackage[colorlinks,urlcolor=blue,linkcolor=blue,citecolor=blue]{hyperref}

\usepackage{color,array}

\usepackage{graphicx}

\usepackage{amsmath,amsfonts}
\usepackage{algorithmic}
\usepackage{algorithm}
\usepackage{array}
\usepackage[caption=false,font=normalsize,labelfont=sf,textfont=sf]{subfig}
\usepackage{textcomp}
\usepackage{stfloats}
\usepackage{url}
\usepackage{verbatim}
\usepackage{cite}
\usepackage{multirow}
\usepackage{booktabs}
\usepackage{algorithm}
\usepackage{algorithmic}
\usepackage{color}
\usepackage{multirow}
\usepackage{amsmath}
\usepackage{amsmath, amssymb, bm}
\usepackage{xcolor}

\usepackage{booktabs} 
\usepackage{pifont}

\begin{document}

\title{CAMSR: Content-Aware State Space Model for Lightweight Image Super-Resolution}

\author{Xiaoyan Lei, Biao Luo, Wenlong Zhang, Weifeng Cao 
\thanks{Xiaoyan Lei and Biao Luo are with the School of Automation, Central South University, Changsha 410083, China. (e-mail: xyan\_lei@163.com; biao.luo@hotmail.com)}
\thanks{Wenlong Zhang is with the Shanghai Artificial Intelligence Laboratory, Shanghai 200233, China. (e-mail: zhangwenlong@pjlab.org.cn)}
\thanks{Weifeng Cao is with the  School of Electrical and Information Engineering, Zhengzhou University of Light Industry, Zhengzhou 450002, Henan, China. (e-mail: weifeng\_cao@163.com)}
}

\markboth{Journal of IEEE Transactions on Artificial Intelligence}
{First A. Author \MakeLowercase{\textit{et al.}}: Bare Demo of IEEEtai.cls for IEEE Journals of IEEE Transactions on Artificial Intelligence}

\maketitle

\begin{abstract}
Mamba has demonstrated significant potential in image super-resolution due to its linear computational complexity and excellent long-range modeling capabilities. Existing studies typically employ multi-directional scanning to overcome Mamba's inherent causal constraints, enhancing spatial relationship modeling.
However, multi-directional scanning significantly increases computational overhead, undermining Mamba's advantage in terms of computational complexity. In this work, we conduct a systematic analysis of multi-directional scanning schemes through LAM visualization results and quantitative metric evaluation. Then, we propose CAMSR, a non-causal lightweight super-resolution model based on Mamba that achieves similar content perception. Specifically, it uses a content-aware sequence generator to cluster content-similar feature tokens and generate a reordered sequence of similar feature clusters. Subsequently, a content-aware state-space equation facilitates long-range pixel interactions and captures global context through prompt learning. Finally, spatial and channel-level attention mechanisms further refine features, achieving an effective balance between reconstruction quality and computational complexity. The experimental results demonstrate that our approach achieves superior performance compared with state-of-the-art methods while using fewer parameters. The code is available at \url{https://github.com/nathan66666/CAMSR.git}.
\end{abstract}

\begin{IEEEImpStatement}
Lightweight image super-resolution (SR) plays a vital role in entertainment, security, and daily applications. However, current lightweight SR methods often produce distorted textures and blurred details. While Mamba attracts attention for its linear complexity and long‑range modeling capability, its inherent causality limits reconstruction quality. To overcome this, we propose a content‑aware state space model that clusters content-similar feature tokens and reorders features into coherent groups, breaking the causal constraint and enhancing correlation among similar regions. With only 371K parameters and 24.1G FLOPs, our method achieves state‑of‑the‑art quantitative results and delivers visually sharper, more detailed reconstructions, making it highly suitable for real‑world resource‑constrained scenarios.

\end{IEEEImpStatement}


\section{Introduction}

\IEEEPARstart{A}{s} the demand for image super-resolution technology grows in mobile and edge devices, lightweight image super-resolution has become a hot topic in the field of computer vision.
Unlike traditional deep learning-based super-resolution methods, which rely on millions or even billions of parameters, lightweight image super-resolution aims to restore low-resolution images to high-resolution images in real time under limited computational power and storage budgets. The core challenge lies in significantly reducing network size, computational complexity, and memory consumption while maintaining or even improving reconstruction quality. 
Due to the inherent local receptive fields and weight-sharing properties of convolutional neural networks (CNNs), they are typically more compact and efficient than fully-connected networks or self-attention models under conditions of limited data and parameters. Consequently, CNNs have become the prevalent choice for lightweight image super-resolution tasks~\cite{tai2017memnet,hui2019lightweight,CARN2018,latticenet2020,luo2022lattice,cao2025hasn,tai2017image,lai2017deep,sun2023hybrid}. 
In addition, self-attention mechanisms~\cite{dosovitskiy2020image} are adept at capturing global dependencies and can adaptively aggregate features, inspiring researchers to explore their potential applications in lightweight image super-resolution.
Some works seek to incorporate efficient attention modules under strict computational budgets by adopting window‑based~\cite{liang2021swinir,zhou2023srformer} or axial factorization~\cite{lu2022tssr} to curb complexity, and by employing depthwise separable convolutions~\cite{liu2025catanet}, low‑rank decomposition~\cite{zhang2022elan} to couple self‑attention with convolutional feature extractors. 
Although these modifications can significantly improve the restoration of high-frequency details and long-distance textures, they are still not lightweight enough.

\begin{figure}[!tbp]
\centering
\includegraphics[width=3in]{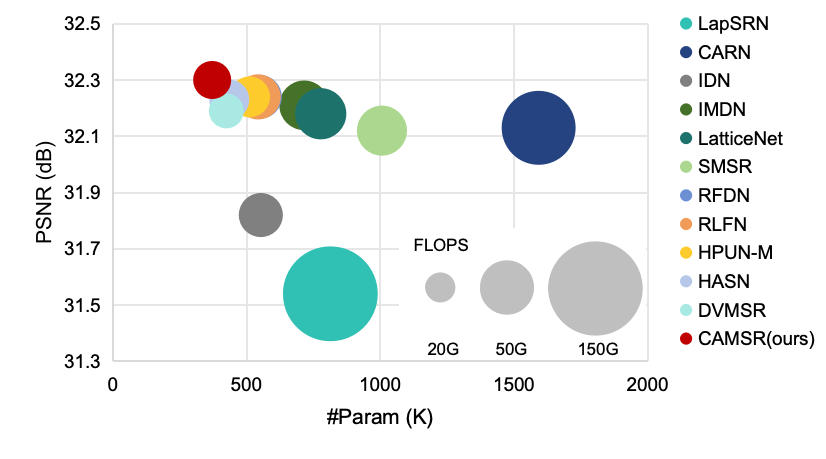}
\caption{Illustration of the overall comparison on Set5
with $\times 4$ scale. Our proposed CAMSR achieves the best
trade-off among the PSNR, parameters, and FLOPs.}
\label{fig:intro}
\end{figure}

Recently, Mamba has attracted widespread attention due to its linear complexity and excellent long‑range modeling capabilities~\cite{vim,gu2023mamba,liu2024vmamba,wang2024globalmamba,huang2024localmamba,yang2403plainmamba,zou2024freqmamba,guo2024mambair,shi2025vmambair,guo2025mambairv2}. 
However, due to its inherent causal nature, it poses a significant challenge for visual tasks that heavily rely on spatial location information. A common method models spatial relationships through multi-directional scanning~\cite{vim,liu2024vmamba,yang2403plainmamba,qiao2024hi}. It increases the computational burden and results in significant feature redundancy. Some existing studies~\cite{wang2024globalmamba,guo2025mambairv2} have explored how to overcome and utilize its causal nature to address limitations in image feature utilisation. However, it remains a challenge to model global information efficiently through precise aggregation and efficient interaction of distant similar pixels.

To address the above challenge, we construct four different scanning methods based on the Mamba architecture and two non-causal Mamba super-resolution models. 
As shown in Figure~\ref{fig:combined}, we visually compare the models in terms of pixel utilization, super-resolution quality, and efficiency metrics.
Furthermore, in Figure~\ref{fig:moti-FM}, we compare our proposed CASG with SGN, the core module of a recent state-of-the-art Mamba-based image restoration model~\cite{guo2025mambairv2}. The visualization shows that CASG can more effectively aggregate content-similar feature tokens.
Based on the above analysis, we propose a novel content-aware non-causal Mamba model named CAMSR for lightweight image super-resolution.
The core component of CAMSR is the Content-Aware State Space Model (CA-SSM), which leverages the Content-Aware Sequence Generator (CASG) to group distant but content-similar feature tokens, thereby enabling efficient long-range interaction and improved global information modeling.
To further enhance the model's performance, we design a Residual Content-Aware Attention Block (RCAB). 
Built upon CA-SSM, RCAB further models spatial dependencies through the Enhanced Spatial Attention (ESA) module and strengthens channel-wise feature interactions using a Convolutional Feed-Forward Network (ConvFFN). Finally, a progressive training strategy is adopted to gradually optimize the model and further improve its super-resolution reconstruction capability.
As shown in Figure~\ref{fig:intro}, CAMSR has achieved state-of-the-art performance. In summary, our main contributions are as follows:
\begin{itemize}

\item We propose CAMSR, a lightweight Mamba-based image super-resolution network that integrates content-aware global sequence modeling with local spatial feature extraction, achieving a favorable trade-off between restoration performance and computational efficiency.

\item We propose a Content-Aware State Space Model (CA-SSM) to alleviate the unidirectional causal constraint of standard Mamba. By enabling content-similar tokens to interact within a single scan, CA-SSM supports efficient fine-grained long-range dependency modeling and global information aggregation.

\item We propose a Content-Aware Sequence Generator (CASG) based on a K-means-like clustering strategy. CASG groups semantically similar feature tokens using shared global cluster centers and generates a content-aware reordered sequence for subsequent state-space modeling.

\end{itemize}

\section{Related Works}
\subsection{Deep Neural Networks for SR}
In recent years, deep neural networks have become the mainstream approach in image super-resolution (SR) due to their powerful representation learning capabilities.
SRCNN~\cite{dong2014learning} is the first method to employ a three-layer convolutional neural network (CNN) for image super-resolution, successfully demonstrating the enormous potential of CNNs in this domain. Since then, a large number of deep neural network-based image super-resolution methods have emerged~\cite{dong2016accelerating,zhang2018image,dong2016image,shi2016real,kim2016accurate,lim2017enhanced,tong2017image,rcan2018,tai2017memnet,zhang2019ranksrgan,zhang2021ranksrgan}, continuously driving performance improvements and achieving results that significantly outperform traditional approaches. Various methods tailored for real-world image super-resolution have also been proposed~\cite{wang2021real,zhang2021designing}. In addition, multi-task learning~\cite{tgsr} and systematic evaluation~\cite{zhang2023seal} have attracted considerable attention. Motivated by the outstanding performance of the Transformer~\cite{vaswani2017attention} in natural language processing, several Transformer-based super-resolution methods~\cite{liang2021swinir,chen2023hat,chen2023activating,cao2025leveraging} combine long-range modeling capabilities with local window partitioning, which greatly reduces computational cost and has sparked widespread research interest.

\subsection{Lightweight Super-Resolution}
Driven by the growing demand for deploying networks on resource-constrained devices, lightweight image super-resolution has become a major research focus ~\cite{tai2017memnet,hui2019lightweight,CARN2018,latticenet2020,luo2022lattice, 9966659}. Consequently, various approaches have been proposed to reduce computational overhead by designing more lightweight network architectures.
For instance, DRRN ~\cite{tai2017image} integrates recursive and residual networks, achieving superior performance with fewer parameters. 
LapSRN ~\cite{lai2017deep} employs transposed convolution for upsampling, enabling progressive multi-scale reconstruction. 
HPUN ~\cite{sun2023hybrid} achieves efficient super-resolution processing by combining pixel-level deconvolution downsampling with self-difference depth separable convolution.
HPINet ~\cite{liu2023coarse} proposes a lightweight global pixel access module that performs cross-attention computation with the most similar image patches to reduce computational costs. 
HASN ~\cite{cao2025hasn} balances performance and efficiency by using depthwise separable convolutions and leveraging complementary channels and spatial attention mechanisms.
CATANet~\cite{liu2025catanet} aggregates tokens with long-range content similarity and solves the local window limitation of transformer-based methods in lightweight design by designing intra-group and inter-group attention mechanisms.
Furthermore, additional strategies have been proposed to further enhance the performance of lightweight image super-resolution methods. For example, network pruning~\cite{li2020dhp}, knowledge distillation ~\cite{liu2020residual,kong2022residual,yu2023dipnet}, progressive training ~\cite{2023ntire,ren2024ninth}, pretrained models ~\cite{liang2021swinir}, self-ensembling ~\cite{liu2025catanet}.
Recently, DVMSR~\cite{lei2024dvmsr} is proposed for lightweight image super-resolution, demonstrating promising potential as a Mamba-based approach.

\begin{figure*}[!htbp]
  \centering
  \subfloat[]{%
    \includegraphics[width=0.42\linewidth]{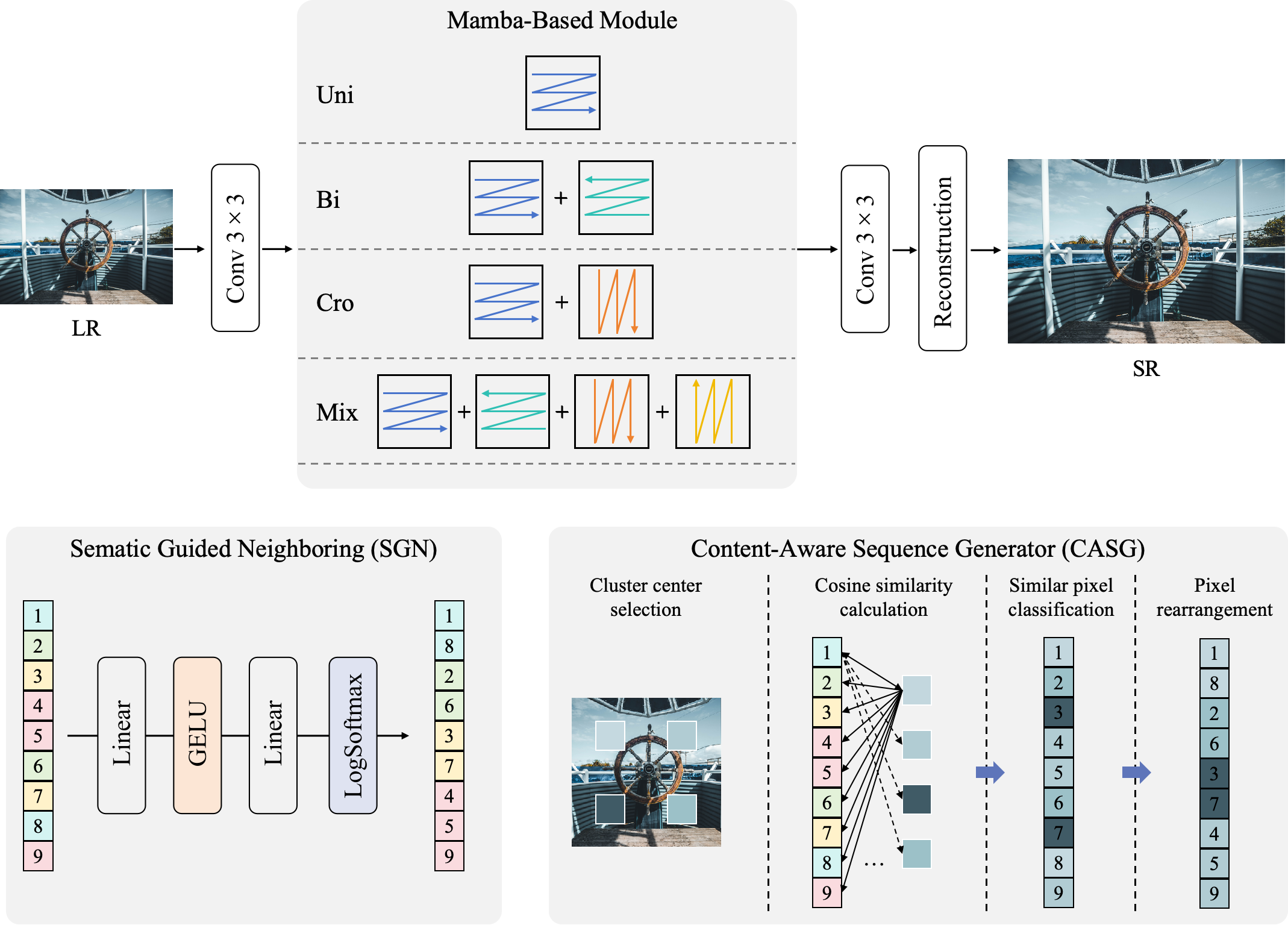}%
    \label{fig:1a}}
  \hfill
  \subfloat[]{%
    \includegraphics[width=0.55\linewidth]{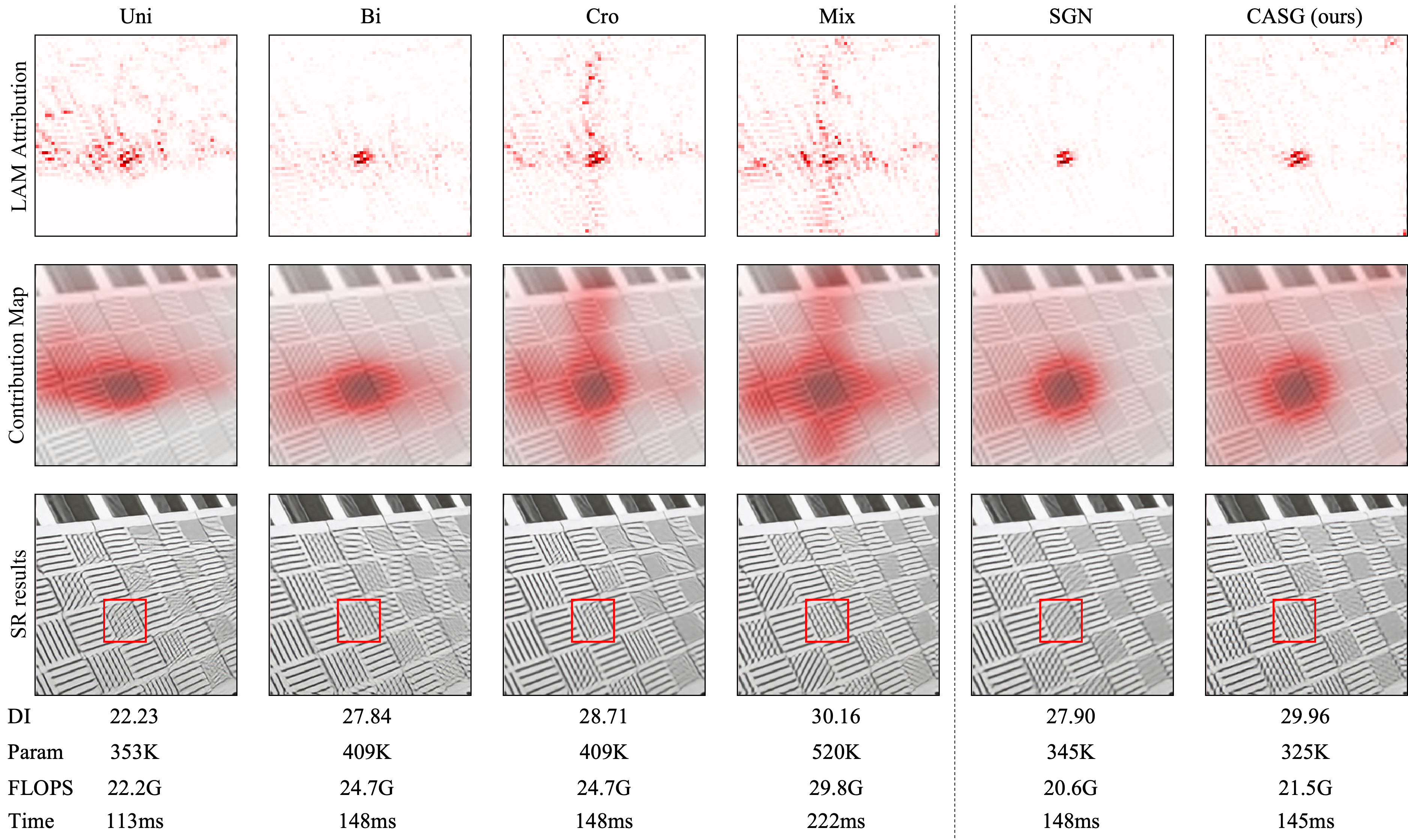}%
    \label{fig:1b}
  }
  \caption{(a) Different scanning mode combinations based on Mamba (denoted as ``Uni", ``Bi", ``Cro" and ``Mix"); Schematic diagram of the scanning sequence generation principles for SGN and CASG. (b) The LAM visualization comparison with different methods. The diffusion index reflects the range of involved pixels. A
higher DI represents a wider range of utilized pixels.}
  \label{fig:combined}
\end{figure*}

\subsection{Mamba in Low-Level Vision Tasks}

The emergence of Vim~\cite{vim} and VMamba~\cite{liu2024vmamba} has drawn significant research attention to Mamba's potential in computer vision. Numerous Mamba-based approaches~\cite{guo2024mambair,qiao2024hi,shi2025vmambair} have demonstrated superior performance by modeling intrinsic spatial relationships through multi-directional scanning strategies. Contrast~\cite{urumbekov2025contrast} further introduces a novel hybrid Mamba-Transformer architecture. Notably, recent research has increasingly focused on achieving global feature extraction through single-scan approaches. For instance, FreqMamba~\cite{zou2024freqmamba} performs 2D scanning in the frequency domain, GlobalMamba~\cite{wang2024globalmamba} constructs a vision Mamba model with causal input formatting, and MambaIRv2~\cite{guo2025mambairv2} introduces an attention-based state space equation that overcomes scan sequence limitations. Building upon these advances, we propose a novel non-causal Mamba-based network that effectively integrates semantic information and models spatial relationships, achieving strong image super-resolution reconstruction performance with a small number of parameters.

\section{Method}
\subsection{Motivation}
\subsubsection{Preliminaries}
In recent years, Mamba~\cite{gu2023mamba} is considered to have the potential to surpass Transformer due to its linear computational complexity and excellent long-range modeling capabilities, and has gained widespread application in computer vision~\cite{liu2024vmamba,huang2024localmamba,yang2403plainmamba}. It can be represented as:

\begin{equation} \label{eq1}
  \begin{split}
  & h_i=\bar{A}h_{i-1}+\bar{B}x_i, \\
  & y_i=Ch_i + Dx_i,
  \end{split}
\end{equation}
where $\bar{A} =exp(\Delta A)$, $\bar{B}=(\Delta A)^{-1}(\bar{A}-I)\cdot \Delta B$. They are the control matrix and the input matrix, respectively. The $C$ is the output matrix.
The state $h_i$ is calculated solely from the previous state $h_{i-1}$ and the current input $x_i$. The output $y_i$ depends solely on the current state $h_i$ and the current input $x_i$. Therefore, the model's output $y_i$ at position $i$ uses only the information from the input sequence ${x_1, x_2, \dots, x_i}$ and is completely independent of future inputs ${x_{i+1}, x_{i+2}, \dots}$. This characteristic makes it particularly suitable for autoregressive tasks involving causal relationships, such as time series forecasting~\cite{patro2024simba} and spatiotemporal forecasting~\cite{tang2024vmrnn}.
However, in low-level vision tasks (such as image restoration, super-resolution, etc.), the inherent unidirectional causal modeling characteristic of state space models (SSMs) limits their ability to effectively capture global image information. To address this limitation, existing Mamba-based methods~\cite{guo2024mambair,qiao2024hi,shi2025vmambair} commonly employ multi-directional scanning strategies (such as bidirectional scanning, cross-scanning, etc.). These strategies break the unidirectional causal constraint, enabling more comprehensive modeling of spatial relationships within images.
\begin{figure}[!htbp]
\centering
\includegraphics[width=3in]{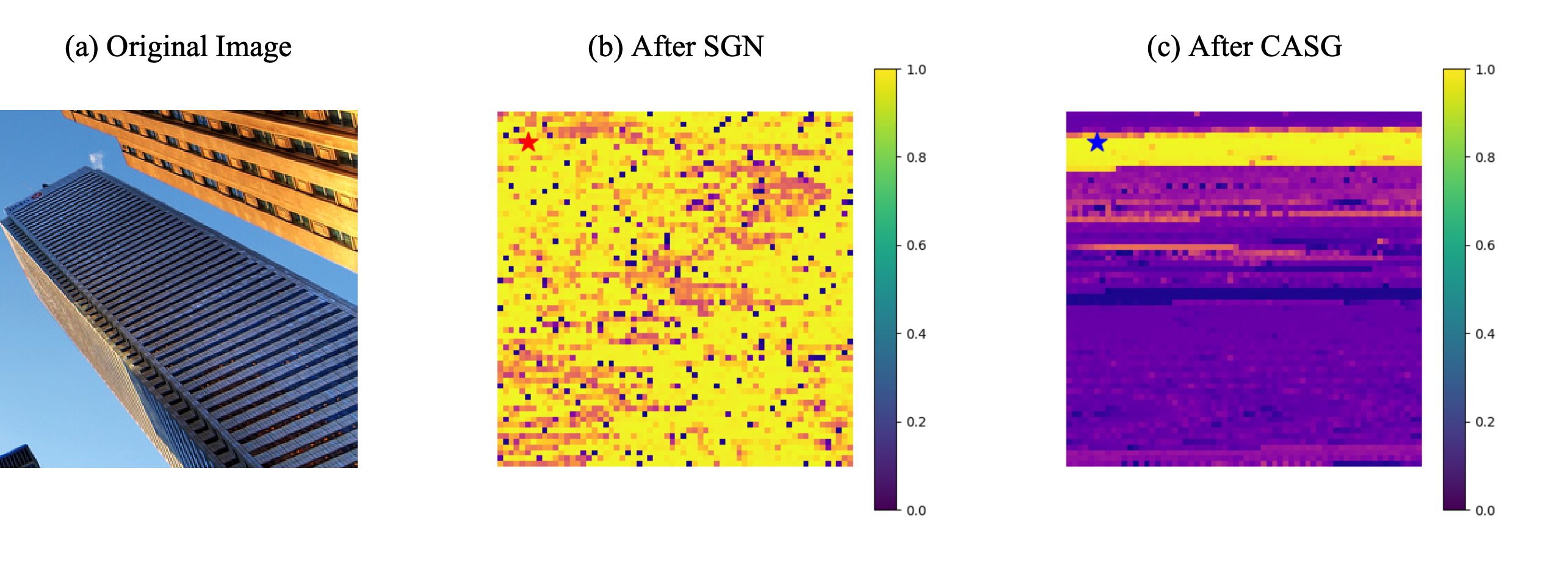}
\caption{Visualization of the comparison between SGN and CASG effects.}
\label{fig:moti-FM}
\end{figure}

\begin{figure*}[!htbp]
\centering
\includegraphics[width=6in]{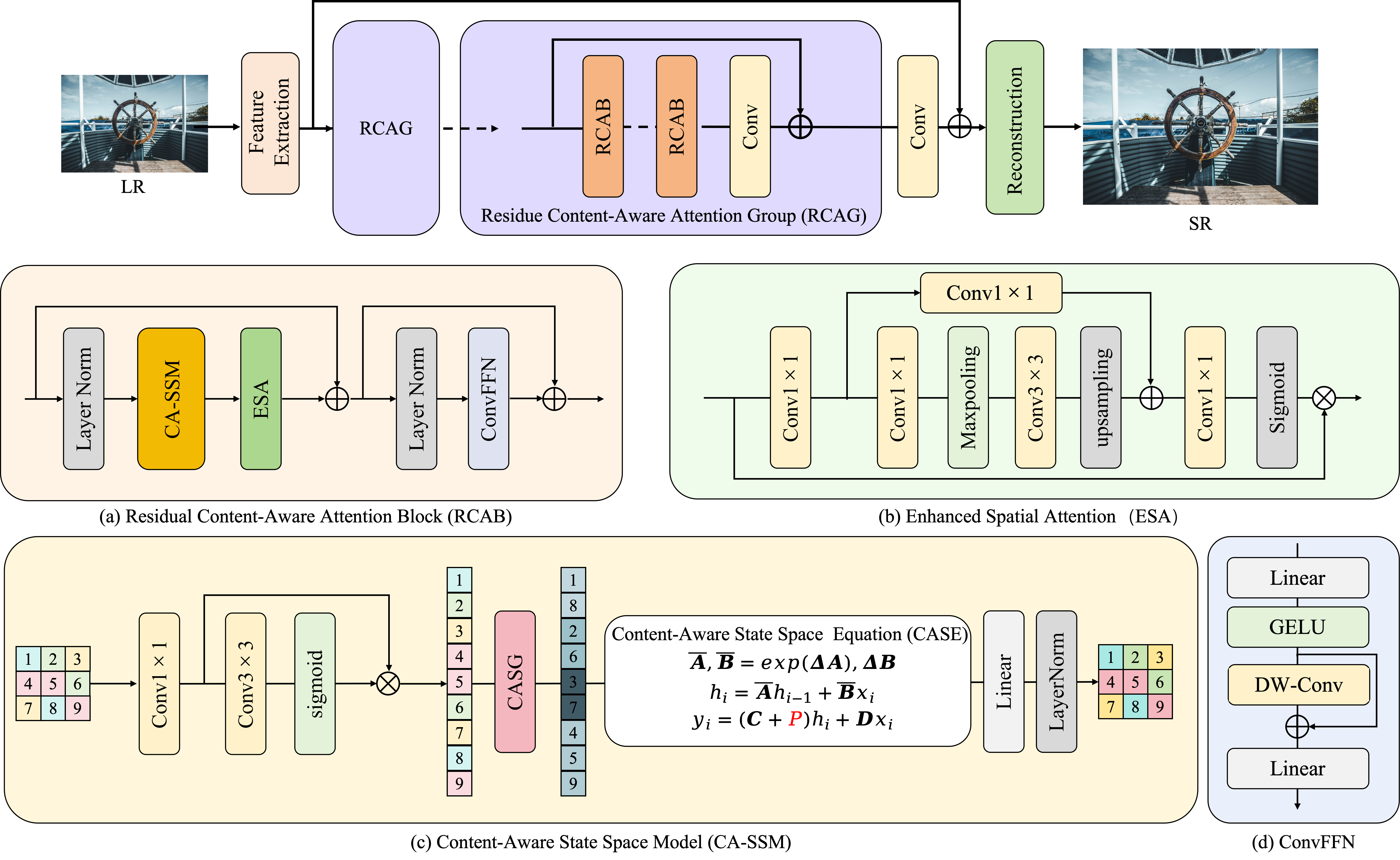}
\caption{The overall architecture of our proposed CAMSR. (a) The structure of Residual Content-Aware Attention Block (RCAB). (b) The structure of Enhanced Spatial Attention (ESA). (c) The structure of Content-Aware State Space Model (CA-SSM). (d) The structure of ConvFFN.}
\label{fig:method1}
\end{figure*}

\subsubsection{Visualization Analysis} 
In order to analyze the existing solutions more intuitively, we use LAM~\cite{lam} to visualize the pixel feature utilization characteristics of several Mamba-based image super-resolution networks, as shown in Figure~\ref{fig:combined}. 
``Uni" refers to Unidirectional horizontal scanning. 
As illustrated in Figure~\ref{fig:combined}(b), the LAM attribution analysis shows that red points appear only in the upper half of the image, while the lower half remains unmarked. 
This confirms that the model relies solely on upper-region features, reflecting the causal constraint of Mamba-based SR approaches. It aligns with the mathematical principles of state space models (Eq.~\ref{eq1}) but is unfavorable for image reconstruction.
``Bi" and ``Cro" represent two distinct bidirectional-scanning patterns—bidirectional scanning and cross scanning, respectively. ``Mix" refers to a fusion of four different scanning directions. As shown in Figure~\ref{fig:combined}(b), we observe that as the number of scanning passes increases: (1) the Diffusion Index (DI) progressively rises; (2) the red regions in the LAM attention maps exhibit broader distribution; (3) compared with the “Uni” scheme, both the dual-scan and quad-scan schemes reduce artifacts in the SR results.
However, these improvements come at the cost of increased parameters, computational complexity, and inference time. Notably, when comparing ``Mix" with bidirectional scanning schemes (``Bi" and ``Cro"), no significant improvement in SR results is observed despite additional scanning passes. This suggests that features extracted through multiple scans exhibit redundancy, which aligns with findings in ~\cite{guo2025mambairv2}.

To address the limitations of conventional sequential scanning while balancing efficiency and contextual awareness, SGN~\cite{guo2025mambairv2} was proposed. 
SGN employs lightweight linear projections to generate semantic routing weights for pixels, producing one-hot assignments that group semantically related pixels into neighboring positions in the sequence. 
The LAM results show that this strategy can effectively alleviate the restriction of causal scanning and promote long-range feature interaction.
However, the reconstructed SR results still contain incorrect texture patterns. We speculate that this may be caused by the routing mechanism relying heavily on high-level semantic responses while insufficiently preserving the continuity of low-level textures, which can lead to inaccurate local detail reconstruction.
Different from SGN, we propose a Content-Aware Sequence Generator (CASG). CASG first initializes $K$ cluster centers by averaging grouped token features. It then computes the cosine similarity between each feature vector and the cluster centers, and assigns all feature vectors to $K$ content-aware groups for sequence rearrangement. During training, the cluster centers are iteratively refined and updated with EMA to better capture the data distribution. During inference, the learned centers are fixed to reduce computational cost, while the token assignments remain input-dependent through cosine-similarity matching. This design provides a more interpretable grouping process and preserves content awareness with limited overhead.
As shown in Figure~\ref{fig:moti-FM}, (b) and (c) visualize the cosine similarity between the feature at the red pentagram location and all other positions, and between the feature at the blue pentagram location and all other positions, respectively. Compared with SGN, CASG produces more coherent similarity responses over semantically and texturally related regions, while suppressing irrelevant responses. This indicates that CASG can more effectively aggregate similar features and facilitate efficient interactions among them, thereby helping reconstruct more accurate image textures.

\subsection{Network Architecture}
The overall network of the proposed CAMSR comprises three modules: shallow feature extraction, deep feature extraction, and image reconstruction, as illustrated in Figure~\ref{fig:method1}. 
The shallow feature extraction is implemented through a $3\times 3$ convolutional layer, which maps the low-resolution input image $I_{LR}\in \mathbb{R}^{H\times W\times 3}$ to a high-dimensional feature space. This operation can be expressed as:
\begin{equation} \label{eq2}
F_S = H_{SF}(I_{LR}),
\end{equation}
where $H_{SF}(\cdot)$ denotes the shallow feature extraction function, and $F_S\in \mathbb{R}^{H\times W\times C}$ represents the extracted shallow features. Subsequently, these shallow features are processed through $M$ cascaded Residual Content-Aware Attention Groups (RCAGs) for deep feature extraction. This process can be recursively formulated as:
\begin{equation} \label{eq3}
F_{D_g} = H_{RCAG_g}(F_{D_{g-1}}),\quad g=1,2,\ldots,G,
\end{equation}
with the initial condition $F_{D_0}=F_S$. 
Each RCAG consists of several Residual Content-Aware Attention Blocks (RCABs), followed by a convolutional layer and a group-level residual connection. After the cascaded RCAGs, a convolutional module is applied to refine the deep features:
\begin{equation} \label{eq4}
F_{D} = H_{CONV}(F_{D_G}),
\end{equation}
where $F_D\in \mathbb{R}^{H\times W\times C}$. In our implementation, $H_{CONV}$ consists of three convolutional operations: a $3\times3$ convolution with LeakyReLU that reduces the channel dimension to one quarter, a $1\times1$ convolution for nonlinear transformation, and a final $3\times3$ convolution that restores the original channel dimension. Finally, global residual learning is adopted by aggregating the shallow and deep features. The reconstructed high-resolution image is obtained by:
\begin{equation} \label{eq5}
I_{SR} = H_{Rec}(F_{D}+F_{S})
\end{equation}
where $H_{Rec}(\cdot)$ denotes the reconstruction module implemented with pixel shuffle~\cite{shi2016real}.

\subsection{Residual Content-Aware Attention Block}

\begin{algorithm}[!bp]
  \caption{Content-Aware Sequence Generator}
  \label{alg:tab_clustering}
  \textbf{Input}: $x \in \mathbb{R}^{B \times L \times C}$\\
  \textbf{Parameter}: number of clusters $K$, number of iterations $T$, EMA decay $\alpha$, stored centers $
  \mathcal{M} \in \mathbb{R}^{K \times C}$, initialization flag $\mathrm{Initted}$\\
  \textbf{Output}: routing matrix $R \in \{0,1\}^{B \times L \times K}$, sorting index $\mathrm{idx} \in
  \mathbb{N}^{B \times L}$, rearranged sequence $x_{\mathrm{r}} \in \mathbb{R}^{B \times L \times C}$

  \begin{algorithmic}[1]
  \STATE $x \gets \mathrm{LayerNorm}(x)$

  \STATE \textcolor{gray}{// Initialize or load cluster centers}
  \IF{$\neg \mathrm{Initted}$}
      \STATE $x_{\mathrm{pad}} \gets \mathrm{PadByFlip}(x, K)$
      \STATE $x_{\mathrm{group}} \gets \mathrm{ReshapeIntoGroups}(x_{\mathrm{pad}}, K)$
      \STATE $\mu \gets \mathrm{Mean}(x_{\mathrm{group}}, \mathrm{dim}=(0,2))$
  \ELSE
      \STATE $\mu \gets \mathcal{M}$
  \ENDIF

  \STATE \textcolor{gray}{// Refine cluster centers during training}
  \IF{Training}
      \FOR{$t \gets 1$ \TO $T$}
          \STATE $\mu \gets \mathrm{CenterIteration}(\mathrm{Normalize}(x), \mathrm{Normalize}(\mu))$
      \ENDFOR
  \ENDIF

  \STATE \textcolor{gray}{// Generate routing matrix and sorting index}
  \STATE $\hat{x} \gets \mathrm{Normalize}(x, \mathrm{dim}=-1)$
  \STATE $\hat{\mu} \gets \mathrm{Normalize}(\mu, \mathrm{dim}=-1)$
  \STATE $S \gets \hat{x}\hat{\mu}^{\top}$ \textcolor{gray}{// $S \in \mathbb{R}^{B \times L \times K}$}
  \STATE $R \gets \mathrm{GumbelSoftmax}(S, \mathrm{hard}=\mathrm{True}, \mathrm{dim}=-1)$
  \STATE $\mathrm{bucket} \gets \arg\max(S, \mathrm{dim}=-1)$
  \STATE $\mathrm{idx} \gets \mathrm{argsort}(\mathrm{bucket}, \mathrm{dim}=-1)$

  \STATE \textcolor{gray}{// Rearrange tokens by semantic assignments}
  \STATE $x_{\mathrm{r}} \gets \mathrm{Gather}(x, \mathrm{dim}=1, \mathrm{index}=\mathrm{Expand}
  (\mathrm{idx}, C))$

  \STATE \textcolor{gray}{// Update stored centers}
  \IF{Training}
      \IF{$\neg \mathrm{Initted}$}
          \STATE $\mathcal{M} \gets \mu$
          \STATE $\mathrm{Initted} \gets \mathrm{True}$
      \ELSE
          \STATE $\mathcal{M} \gets \alpha \mathcal{M} + (1-\alpha)\mu$
      \ENDIF
  \ENDIF

  \STATE \textbf{return} $R$, $\mathrm{idx}$, $x_{\mathrm{r}}$
  \end{algorithmic}
  \end{algorithm}

The structure of the Residual Content-Aware Attention Block (RCAB) is shown in Figure~\ref{fig:method1}(a). Given an input feature, RCAB first applies layer normalization to the input feature. The normalized feature is then fed into the Content-Aware State Space Model (CA-SSM) to capture long-range dependencies among content-related regions. After that, Enhanced Spatial Attention (ESA) is applied to further emphasize informative spatial regions. The ESA-refined feature is added to the CA-SSM output, and the resulting feature is then combined with the original input through a residual connection. Finally, another layer normalization followed by ConvFFN is used for nonlinear transformation and local spatial interaction, with an additional residual connection to stabilize feature propagation.

\noindent\textbf{Enhanced Spatial Attention (ESA).}
ESA is used to highlight informative spatial regions after global dependency modeling by CA-SSM. As shown in Figure~\ref{fig:method1}(b), ESA employs a series of operations, including $1\times1$ convolution, strided $3\times3$ convolution, max pooling, and $3\times3$ convolution, to extract spatial cues at different resolutions. The extracted spatial representation is then upsampled and passed through a sigmoid activation to generate an attention map, which is multiplied with the input feature to enhance spatially important regions.

\noindent\textbf{ConvFFN.}
ConvFFN combines a typical MLP structure with depthwise convolution to model both channel-wise transformation and local spatial interactions, as illustrated in Figure~\ref{fig:method1}(d). It consists of two linear layers with a GELU activation in between. A depthwise convolution branch is inserted after the activation and added to the intermediate feature, enabling the feed-forward network to capture local spatial context while maintaining efficient channel transformation.

\subsection{Content-Aware State Space Model}
The Content-Aware State Space Model (CA-SSM) is a non-causal modeling framework based on Mamba, as shown in Figure~\ref{fig:method1}(c). 
Specifically, given an input feature map, CA-SSM first applies a $1\times1$ convolution to project the features into a hidden space. It then uses a $3\times3$ depth-wise convolution followed by a sigmoid activation to generate a content-aware gating map. This gating map modulates the projected features through element-wise multiplication while preserving the original spatial structure. The gated features are then flattened into a 1-D sequence and passed through the Content-Aware Sequence Generator (CASG), which clusters tokens with similar semantic representations and rearranges the sequence accordingly. The rearranged sequence is fed into the Content-Aware State-space Equation (CASE), enabling long-distance interactions among semantically similar tokens and capturing global contextual information.

\subsubsection{Content-Aware State-space Equation}

The Content-Aware State-space Equation (CASE) follows the adaptive state-space formulation in ASE~\cite{guo2025mambairv2}. To inject content-aware semantic information into the state space model, CASE constructs a prompt matrix $P$ from the token-to-cluster routing matrix and a low-rank prompt pool:
\begin{equation}
  \label{eq:P}
  P = R \cdot (MN),
  \end{equation}
where $R \in \{0,1\}^{B \times L \times K}$ is the one-hot routing matrix obtained by applying hard Gumbel-Softmax to the similarity matrix $S \in \mathbb{R}^{B \times L \times K}$. The calculation of $S$ is detailed in Algorithm~\ref{alg:tab_clustering}. Here, $B$ denotes the batch size, $L$ is the flattened image sequence length, and $K$ is the number of semantic clusters or prompt bases. The matrices $M \in \mathbb{R}^{K \times r}$ and $N \in \mathbb{R}^{r \times d}$ are two learnable low-rank prompt embeddings, where $r$ is the inner rank and $d$ is the number of hidden states in Mamba. Therefore, $MN \in \mathbb{R}^{K \times d}$ forms a semantic prompt pool, and $P \in \mathbb{R}^{B \times L \times d}$ assigns each token a content-aware prompt according to its semantic cluster.
This design allows each token to query a semantically representative prompt, which is injected into the state-space equation to enhance content-aware modeling. As a result, the model can strengthen long-range interactions among semantically related but spatially distant pixels, improving its ability to capture global information beyond the local scanning path.

\subsubsection{Content-Aware Sequence Generator}

The process of the Content-Aware Sequence Generator (CASG) is illustrated in Algorithm~\ref{alg:tab_clustering}. Given input features $x \in \mathbb{R}^{B \times L \times C}$, CASG first applies layer normalization to obtain normalized token representations. If the cluster centers are not initialized, the input sequence is padded and reshaped into $K$ groups. The initial cluster centers are then computed by averaging features within each group across both the batch and token dimensions. During training, the cluster centers are iteratively refined using a k-means-like update based on cosine similarity.

Given cluster centers $\mu \in \mathbb{R}^{K \times C}$, CASG first computes the cosine similarity between each token and all cluster centers:
  \begin{equation}
  \label{eq:CI_1}
  S_{b,i,k} =
  \frac{\bar{x}_{b,i} \cdot \bar{\mu}_k}
  {\|\bar{x}_{b,i}\| \cdot \|\bar{\mu}_k\|},
  \quad b \in [1,B],\ i \in [1,L],\ k \in [1,K],
  \end{equation}
where $S \in \mathbb{R}^{B \times L \times K}$ is the similarity tensor, and $\bar{x}$ and $\bar{\mu}$ denote the normalized token features and cluster centers, respectively. Each token is assigned to the cluster center with the highest similarity score:
  \begin{equation}
  \label{eq:CI_2}
  \mathrm{bucket}_{b,i} = \arg\max_k S_{b,i,k}.
  \end{equation}
  The number of tokens assigned to each cluster is computed as:
  \begin{equation}
  \label{eq:CI_3}
  \mathrm{count}_k =
  \sum_{b=1}^{B} \sum_{i=1}^{L}
  \mathbf{1}\left(\mathrm{bucket}_{b,i}=k\right).
  \end{equation}
For each cluster, the assigned token features are aggregated across the batch and sequence dimensions:
  \begin{equation}
  \label{eq:CI_4}
  \tilde{\mu}_k =
  \sum_{b=1}^{B} \sum_{i=1}^{L}
  \mathbf{1}\left(\mathrm{bucket}_{b,i}=k\right) \cdot \bar{x}_{b,i}.
  \end{equation}
For non-empty clusters, the normalized aggregated feature is used as the updated center, while empty clusters retain their previous centers:
  \begin{equation}
  \label{eq:CI_5}
  \mu_k^{\mathrm{new}} =
  \begin{cases}
  \frac{\tilde{\mu}_k}{\|\tilde{\mu}_k\|}, & \mathrm{if}\ \mathrm{count}_k > 0, \\
  \mu_k, & \mathrm{otherwise}.
  \end{cases}
  \end{equation}
After center refinement, CASG recomputes the similarity between each token and the updated centers. The one-hot routing matrix $R$ is generated from the similarity matrix using hard Gumbel-Softmax, while the sorting indices are obtained from the maximum-similarity cluster assignments. Tokens are then sorted according to their assigned cluster indices, producing a rearranged sequence in which semantically similar tokens are grouped together. During training, the cluster centers are updated using exponential moving average (EMA), which stabilizes the centers across mini-batches. During inference, CASG directly uses the EMA-updated centers learned during training and skips iterative center refinement, thereby reducing computational cost.

\begin{table*}[!htpb]
\small
\centering
\begin{center}
\caption{Benchmark results with bicubic degradation. We show average PSNR \& SSIM values for scaling factor $\times4$. We highlight the top-2 least params, FLOPs, and performance on each dataset with \textbf{\textcolor{red}{bold red}} (best) and \underline{\textcolor{blue}{underlined blue}} (second), respectively. + denotes the results are generated with self-ensemble.}
\scalebox{0.9}{

\begin{tabular}{l |c|c|c|c|c|c|c|c|c|c|c|c|c}
\hline
\multirow{2}{*}{Method Name}  & \multirow{2}{*}{Scale} & \multirow{2}{*}{\#Params} & \multirow{2}{*}{FLOPs} & \multicolumn{2}{c}{Set5} & \multicolumn{2}{|c}{Set14} & \multicolumn{2}{|c}{BSD100} & \multicolumn{2}{|c}{Urban100} & \multicolumn{2}{|c}{Manga109}\\
\cline{5-14}
 & & & & PSNR & SSIM & PSNR & SSIM & PSNR & SSIM & PSNR & SSIM & PSNR & SSIM \\
\hline
\hline

Bicubic & & - & - & 33.66 & 0.9299 & 30.24 & 0.8688 & 29.56 & 0.8431 & 26.88 & 0.8403 & 30.80 & 0.9339 \\
FSRCNN~\cite{dong2016accelerating}  & & \textbf{\textcolor{red}{13K}}  & \textbf{\textcolor{red}{6.0G}} & 37.00 & 0.9558 & 32.63 & 0.9088 & 31.53 & 0.8920 & 29.88 & 0.9020 & 36.67 & 0.9710 \\
VDSR~\cite{kim2016accurate}  & & 666K  &612.6G & 37.53 & 0.9587 & 33.03 & 0.9124 & 31.90 & 0.8960 & 30.76 & 0.9140 & 37.22 & 0.9750 \\
DRCN~\cite{kim2016deeply}   & & 1774K  & 17974.3G & 37.63 & 0.9588 & 33.04 & 0.9118 & 31.85 & 0.8942 & 30.75 & 0.9133 & 37.55 & 0.9732 \\
MemNet~\cite{tai2017memnet}   & & 678K  &2662.4G & 37.78 & 0.9597 & 33.28 & 0.9142 & 32.08 & 0.8978 & 31.31 & 0.9195 & 37.72 & 0.9740 \\
IDN~\cite{IDN2018}  & $\times 2$ & 553K & 127.7G & 37.83 & 0.9600 & 33.30 & 0.9148 & 32.08 & 0.8985 & 31.27 & 0.9196 & 38.01 & 0.9749 \\
CARN~\cite{CARN2018}  & & 1592K  & 222.8G & 37.76 & 0.9590 & 33.52 & 0.9166 & 32.09 & 0.8978 & 31.92 & 0.9256 & 38.36 & 0.9765 \\
IMDN~\cite{hui2019lightweight}  & & 694K  & 158.8G & 38.00 & 0.9605 & 33.63 & 0.9177 & 32.19 & 0.8996 & \underline{\textcolor{blue}{32.17}} & \underline{\textcolor{blue}{0.9283}} & \underline{\textcolor{blue}{38.88}} & 0.9774 \\
RFDN~\cite{liu2020residual}  & & 534K  & - & \underline{\textcolor{blue}{38.05}} & 0.9606 & \underline{\textcolor{blue}{33.68}} & \underline{\textcolor{blue}{0.9184}} & 32.16 & 0.8994 & 32.12 & 0.9278 & 38.88 & 0.9773 \\
CAMSR  & &  352K & 22.9G& 38.01 & \underline{\textcolor{blue}{0.9609}} & 33.64 & 0.9181 & \underline{\textcolor{blue}{32.18}} & \underline{\textcolor{blue}{0.9004}} & 32.04 &  0.9265 & 38.74 & \underline{\textcolor{blue}{0.9774}} \\
CAMSR+  & & \underline{\textcolor{blue}{352K}}  & \underline{\textcolor{blue}{22.9G}} & \textbf{\textcolor{red}{38.08}} & \textbf{\textcolor{red}{0.9612}} & \textbf{\textcolor{red}{33.73}} & \textbf{\textcolor{red}{0.9189}} & \textbf{\textcolor{red}{32.24}} & \textbf{\textcolor{red}{0.9011}} & \textbf{\textcolor{red}{32.32}} & \textbf{\textcolor{red}{0.9290}} &  \textbf{\textcolor{red}{39.01}} &  \textbf{\textcolor{red}{0.9779}}\\

\midrule
Bicubic & &- & - &  30.39 & 0.8682 & 27.55 & 0.7742 & 27.21 & 0.7385 & 24.46 & 0.7349 & 26.95 & 0.8556 \\

FSRCNN~\cite{dong2016accelerating}  & & \textbf{\textcolor{red}{13K}} & \textbf{\textcolor{red}{5.0G}} &  33.18 & 0.9140 & 29.37 & 0.8240 & 28.53 & 0.7910 & 26.43 & 0.8080 & 31.10 & 0.9210 \\
VDSR~\cite{kim2016accurate}  & & 666K & 612.6G &  33.66 & 0.9213 & 29.77 & 0.8314 & 28.82 & 0.7976 & 27.14 & 0.8279 & 32.01 & 0.9340 \\
DRCN~\cite{kim2016deeply}   & & 1774K & 17974.3G &  33.82 & 0.9226 & 29.76 & 0.8311 & 28.80 & 0.7963 & 27.15 & 0.8276 & 32.24 & 0.9343 \\

MemNet~\cite{tai2017memnet}   & & 678K & 2662.4G &  34.09 & 0.9248 & 30.00 & 0.8350 & 28.96 & 0.8001 & 27.56 & 0.8376 & 32.51 & 0.9369 \\
IDN~\cite{IDN2018}  & $\times 3$ & 553K & 57.0G &  34.11 & 0.9253 & 29.99 & 0.8354 & 28.95 & 0.8013 & 27.42 & 0.8359 & 32.71 & 0.9381 \\

CARN~\cite{CARN2018}  & & 1592K & 118.8G &  34.29 & 0.9255 & 30.29 & 0.8407 & 29.06 & 0.8034 & 28.06 & 0.8493 & 33.50 & 0.9440 \\
IMDN~\cite{hui2019lightweight}  & & 703K & 71.5G &  34.36 & 0.9270 & 30.32 & 0.8417 & 29.09 & 0.8046 & 28.17 & 0.8519 & 33.61 & 0.9445 \\
RFDN~\cite{liu2020residual}  & & 541K & - &  \underline{\textcolor{blue}{34.41}} & 0.9273 & \underline{\textcolor{blue}{30.34}} & \underline{\textcolor{blue}{0.8420}} & \underline{\textcolor{blue}{29.09}} & 0.8050 & \underline{\textcolor{blue}{28.21}} & \underline{\textcolor{blue}{0.8525}} & \underline{\textcolor{blue}{33.67}} & \underline{\textcolor{blue}{0.9449}} \\
CAMSR & &  361K & 23.4G& 34.35 & \underline{\textcolor{blue}{0.9274}} & 30.32 & 0.8416 & 29.08 & \underline{\textcolor{blue}{0.8066}} & 28.10 & 0.8508 & 33.38 & 0.9435   \\
CAMSR+  & &  \underline{\textcolor{blue}{361K}} & \underline{\textcolor{blue}{23.4G}} & \textbf{\textcolor{red}{34.47}} & \textbf{\textcolor{red}{0.9282}} & \textbf{\textcolor{red}{30.42}} & \textbf{\textcolor{red}{0.8432}} & \textbf{\textcolor{red}{29.15}} & \textbf{\textcolor{red}{0.8079}} & \textbf{\textcolor{red}{28.31}} & \textbf{\textcolor{red}{0.8543}} & \textbf{\textcolor{red}{33.74}} & \textbf{\textcolor{red}{0.9455}} \\

\midrule
Bicubic  & & - & - & 28.42 & 0.8104 & 26.00 & 0.7027 & 25.96 & 0.6675 & 23.14 & 0.6577 & 24.89 & 0.7866 \\

FSRCNN~\cite{dong2016accelerating}  & & \textbf{\textcolor{red}{13K}} & \textbf{\textcolor{red}{4.6G}}  & 30.72 & 0.8660  & 27.61 & 0.7550  & 26.98 & 0.7150  & 24.62 & 0.7280  & 27.90 & 0.8610\\

VDSR~\cite{kim2016accurate}  & & 665K & 612.6G & 31.35 & 0.8830 & 28.02 & 0.7680 & 27.29 & 0.7260 & 25.18 & 0.7540 & 28.83 & 0.8870\\

DRCN~\cite{kim2016deeply}  & & 1774K & 9788.7G & 31.53 & 0.8854 & 28.02 & 0.7670 & 27.23 & 0.7233 & 25.18 & 0.7524 & 28.93 & 0.8854\\

LapSRN~\cite{lai2017deep}  & & 813K & 149.4G & 31.54 & 0.8850 & 28.19 & 0.7720 & 27.32 & 0.7280 & 25.21 & 0.7560 & 29.09 & 0.8845\\

MemNet~\cite{tai2017memnet}  & & 677K & 623.9G & 31.74 & 0.8893 & 28.26 & 0.7723 & 27.40 & 0.7281 & 25.50 & 0.7630 & 29.42 & 0.8942\\

CARN~\cite{CARN2018}  & & 1592K & 90.9G & 32.13 & 0.8937 & 28.60 & 0.7806 & 27.58 & 0.7349 & 26.07 & 0.7837 & 30.47 & 0.9084\\

IDN~\cite{IDN2018}  & & 553K & 32.3G & 31.82 & 0.8903 & 28.25 & 0.7730 & 27.41 & 0.7297 & 25.41 & 0.7632 & 29.41 & 0.8942\\

SRFBN-S~\cite{SRFBN-S2019}  &  & 483K & 852.9G & 31.98 & 0.8923 & 28.45 & 0.7779 & 27.44 & 0.7313 & 25.71 & 0.7719 & 29.91 & 0.9008\\

IMDN~\cite{hui2019lightweight}  & $\times 4$ & 715K & 40.9G & 32.21 & 0.8948 & 28.58 & 0.7811 & 27.56 & 0.7353 & 26.04 & 0.7838 & 30.45 & 0.9075 \\

LatticeNet~\cite{latticenet2020}  & & 777K & 43.6G & 32.18 & 0.8943 & 28.61 & 0.7812 & 27.57 & 0.7355 & 26.14 & 0.7844  & - & - \\

SMSR~\cite{SMSR2021}  & & 1006K & 41.6G & 32.12 & 0.8932 & 28.55 & 0.7808 & 27.55 & 0.7351 & 26.11 & 0.7868 & 30.54 & 0.9085 \\

RFDN~\cite{liu2020residual}  & & 550K & 31.6G & 32.24& 0.8952 & 28.61& 0.7819&  27.57& 0.7360 & 26.11& 0.7858 &  \underline{\textcolor{blue}{30.58}} & 0.9089\\

RLFN~\cite{kong2022residual}  & & 543K  & 33.9G &  32.24 & 0.8952 &  28.62 & 0.7813 &  27.60 & 0.7364  &  \underline{\textcolor{blue}{26.17}} &  {0.7877} & – & – \\

HPUN-M~\cite{sun2023hybrid}  & & 511K & 27.7G &  \underline{\textcolor{blue}{32.24}} & 0.8950 & 28.66 & 0.7828 & 27.60 & 0.7371 & 26.12 & \underline{\textcolor{blue}{0.7878}} & 30.55 &  \underline{\textcolor{blue}{0.9089}} \\

HASN~\cite{cao2025hasn}   & & 435K  & 26.6G & 32.23 &  \underline{\textcolor{blue}{0.8960}} &   \underline{\textcolor{blue}{28.66}} &  \underline{\textcolor{blue}{0.7830}} &   \underline{\textcolor{blue}{27.62}} &  {0.7387}  & 26.13 & 0.7869 &  30.50 & 0.9077\\


DVMSR~\cite{lei2024dvmsr} & & 424K & \underline{\textcolor{blue}{20.2G}} & 32.19 & 0.8955 & 28.61 & 0.7823 & 27.58 & 0.7379 & 26.03 & 0.7838 &  30.48 & 0.9084 \\

CAMSR   & & {371K} & {24.1G} & 32.22  & 0.8957  & 28.63  & 0.7825 & 27.61  & \underline{\textcolor{blue}{0.7389}} & 26.07  & 0.7852 & 30.54   & 0.9086 \\

CAMSR+   & & \underline{\textcolor{blue}{371K}} & 24.1G & \textbf{\textcolor{red}{32.30}} & \textbf{\textcolor{red}{0.8968}} &\textbf{\textcolor{red}{28.70}} & \textbf{\textcolor{red}{0.7842}} & \textbf{\textcolor{red}{27.66}}  & \textbf{\textcolor{red}{0.7401}} & \textbf{\textcolor{red}{26.24}}  & \textbf{\textcolor{red}{0.7896}} & \textbf{\textcolor{red}{30.82}}  & \textbf{\textcolor{red}{0.9117}} \\
\hline
\end{tabular}}
\label{tab:results}
\end{center}
\end{table*}

\section{Experiments}
\subsection{Experimental Settings}

\noindent\textbf{Datasets and Metrics.} We train the model using DF2K~\cite{div2k}, a high-quality dataset widely used for SR tasks. During testing, we select five standard benchmark datasets: Set5~\cite{Set5}, Set14~\cite{Set14}, BSD100~\cite{B100}, Urban100~\cite{Urban100} and Manga109~\cite{Manga109}. The low-resolution images are generated from the ground truth images by the ``bicubic'' downsampling in MATLAB. The performance is evaluated using PSNR and SSIM on the Y channel from the YCbCr color space. FLOPs is measured when the input is $3\times 256\times 256$.

\noindent\textbf{Implementation Details.} 
To evaluate the performance of our method across different SR scales, we conduct experiments with scaling factors of $\times 2$, $\times 3$, and $\times 4$. For $\times 4$ SR, we adopt a two-stage training strategy. In the first stage, LR images are cropped into $64\times64$ patches and the model is trained for $400k$ iterations. In the second stage, the patch size is enlarged to $80\times80$, and the model is further trained for $500k$ iterations with the other settings unchanged. Data augmentation is performed using random rotation and horizontal flipping. The mini-batch size is set to 32, and the initial learning rate is $2\times10^{-4}$. A multi-step learning rate schedule is adopted, where the learning rate is halved at the $250k$, $400k$, $450k$, and $475k$ iterations in the second stage. We use the Adam optimizer with $ \beta_1=0.9$ and $\beta_2=0.99$. CAMSR is trained on an NVIDIA RTX 3090 GPU. The model consists of 6 RCAGs, each containing one RCAB.

\subsection{Comparison on Lightweight Image Super-Resolution}
\begin{figure*}[!htbp]
\centering
\includegraphics[width=6.5in]{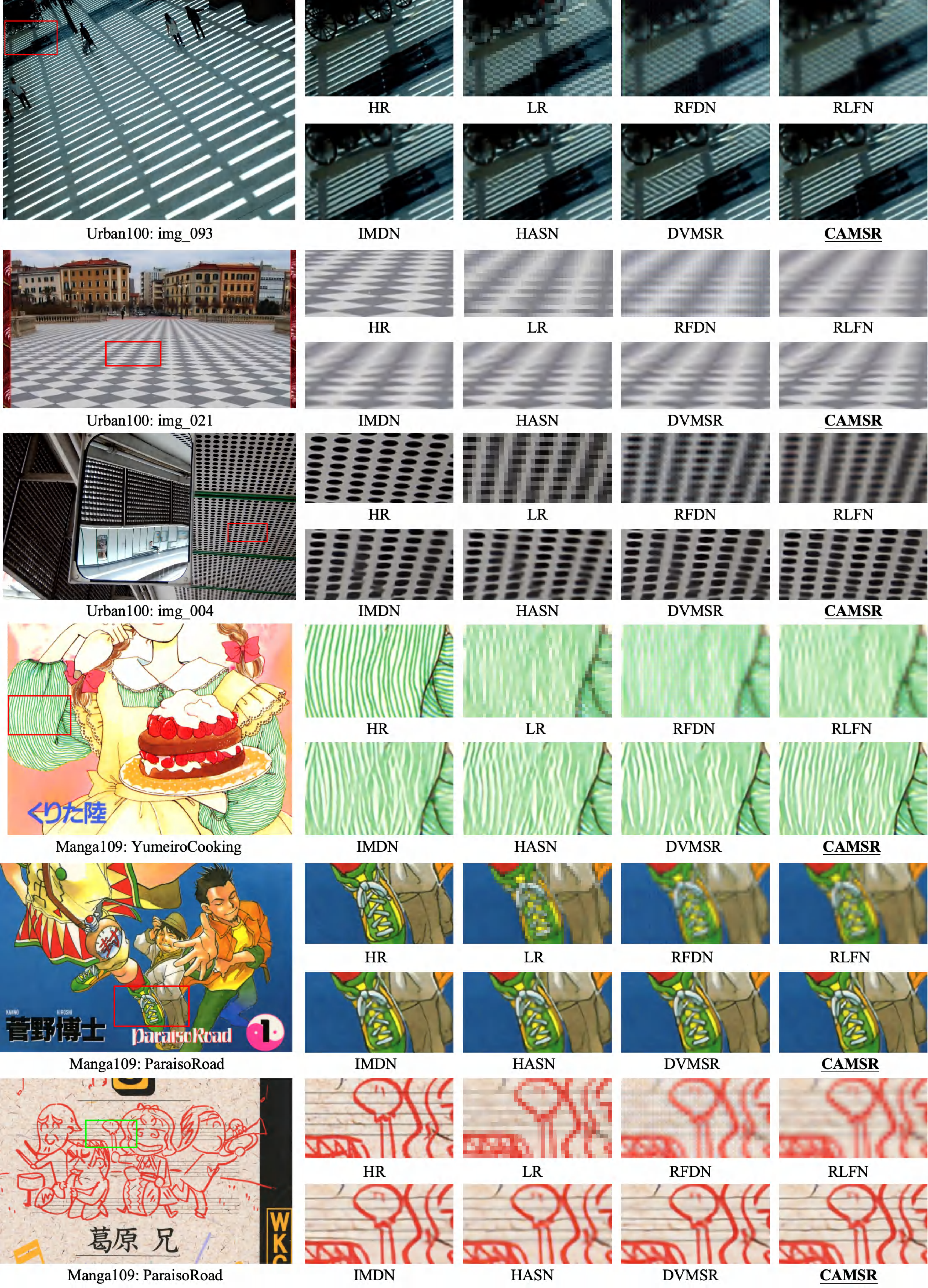}
\caption{The visual comparisons of CAMSR and other state-of-the-art lightweight SR methods.}
\label{fig:suppl_2}
\end{figure*}

We mainly focus on the $\times4$ SR setting, while the $\times2$ and $\times3$ results are provided for reference. We compare CAMSR with commonly used lightweight SR models, including FSRCNN~\cite{dong2016accelerating}, VDSR~\cite{kim2016accurate}, DRCN~\cite{kim2016deeply}, LapSRN~\cite{lai2017deep}, MemNet~\cite{tai2017memnet}, CARN~\cite{CARN2018}, IDN~\cite{IDN2018}, SRFBN- S~\cite{SRFBN-S2019}, IMDN~\cite{hui2019lightweight}, LatticeNet~\cite{latticenet2020}, SMSR~\cite{SMSR2021}, RFDN~\cite{liu2020residual}, RLFN~\cite{kong2022residual}, HPUN-M~\cite{sun2023hybrid}, HASN~\cite{cao2025hasn}, and DVMSR~\cite{lei2024dvmsr}. Table~\ref{tab:results} reports the quantitative results on five benchmark datasets. CAMSR achieves competitive performance with a comparable number of parameters and FLOPs. Compared with the Mamba-based DVMSR, CAMSR has fewer parameters and obtains better PSNR/SSIM results on most test datasets. Moreover, CAMSR+ achieves the best PSNR and SSIM on all test sets under the $\times4$ setting, demonstrating the effectiveness and efficiency of the proposed method.
\\
\textbf{Visualization Analysis.}
Figure~\ref{fig:suppl_2} presents some visual comparison results, demonstrating CAMSR's outstanding semantic reconstruction capability and detail restoration performance.
\subsection{Comparison with Transformer-Based Method}
CATANet \cite{liu2025catanet} is a novel Transformer-based lightweight image super-resolution method that aggregates tokens with long-range content similarity, achieving improved efficiency while maintaining strong performance. To ensure a fair comparison, we retrain CATANet within our code framework under identical training configurations and with comparable model parameters. As shown in Table~\ref{tab:cluster}, our CAMSR achieves slightly better performance on real-world test sets. Notably, despite having a similar number of parameters, CAMSR reduces FLOPs by 36\% and maximum memory usage by 87\% compared to CATANet.

\begin{table}[!htbp]
    \centering
    \caption{Comparison with Transformer-Based Method. The best results are highlighted in \textbf{bold}.}
    \resizebox{1\linewidth}{!}{
    \begin{tabular}{l|cccccc|c}
        \toprule
        \multirow{2}{*}{Method} & \multirow{2}{*}{\#Params[K]} & \multirow{2}{*}{FLOPs[G]} & \multirow{2}{*}{Time[ms]} & \multirow{2}{*}{Max Memory[M]}& RealSR~\cite{realsr} \\
         & & & & & PSNR($\uparrow$)/SSIM($\uparrow$)/LPIPS($\downarrow$)  \\
        \midrule
        CATANet~\cite{liu2025catanet} & 379 & 37.5 & 238 & 7956 &27.61/0.7784/0.4420  \\
        CAMSR & \textbf{371} & \textbf{24.1} & \textbf{229} & \textbf{978} & \textbf{27.62}/\textbf{0.7785}/\textbf{0.4407}   \\
        \bottomrule
    \end{tabular}}
    \label{tab:cluster}
\end{table}
\subsection{Comparison on Real-World Image Super-Resolution}
\begin{figure}[!htbp]
\centering
\includegraphics[width=3.4in]{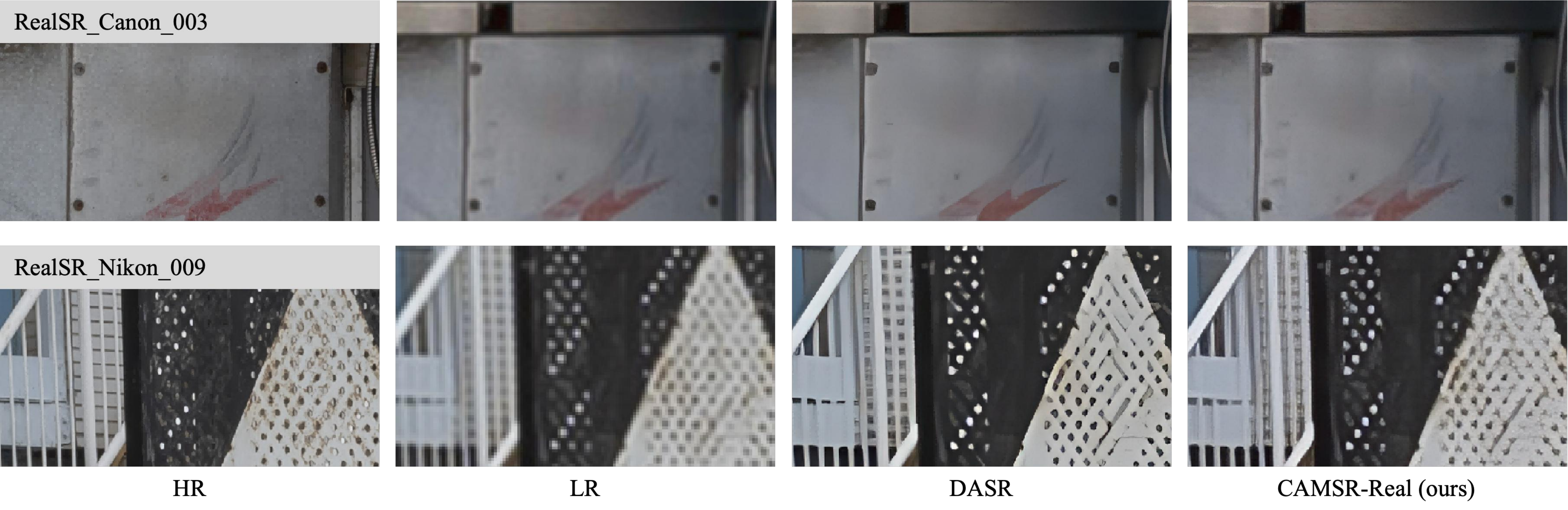}
\caption{The visual results of GAN-based methods on real-world images.}
\label{fig:camsr-real}
\end{figure}

To further examine the robustness of CAMSR under unseen degradations, we conduct experiments on real-world SR benchmarks. The quantitative results are reported in Table~\ref{tab:real}. Among the compared methods, RFDN, RLFN, DVMSR, and CAMSR are MSE-based SR models, while DASR~\cite{dasr} is a representative degradation-aware real-world SR method.
Following Real-ESRGAN~\cite{realesrgan}, CAMSR-Real is trained based on CAMSR using the DASR degradation model.
As shown in Table~\ref{tab:real}, CAMSR achieves competitive PSNR performance among MSE-based methods while using only 371K parameters. Compared with the Mamba-based DVMSR, CAMSR achieves comparable PSNR and slightly better LPIPS on RealSR-canon and RealSR-nikon. For GAN-based methods, CAMSR-Real achieves the best LPIPS on RealSR-canon and RealSR-nikon, indicating that the proposed architecture can also benefit from GAN-based training. Although CAMSR and CAMSR-Real do not consistently outperform all compared methods across all datasets and metrics, their strong performance with a compact model size suggests promising potential for real-world degradation scenarios.
Furthermore, since GAN-based methods often produce better visual quality, we also provide a visual comparison, as shown in Figure~\ref{fig:camsr-real}. CAMSR-Real reconstructs more realistic details without excessive smoothing.

\begin{table}[!htbp]
    \centering
    \caption{Quantitative Comparison on Images with Real-World Degradations. The best results are highlighted in \textbf{bold}.}
    \label{tab:real}
    \resizebox{1\linewidth}{!}{
    \begin{tabular}{l|ccccc|cc}
        \toprule
        \multirow{2}{*}{Datasets} & Metrics & RFDN & RLFN & DVMSR & CAMSR & DASR & CAMSR-Real\\
        \cmidrule{2-8}
        & \#Param & 550K & 543K & 424K & 371K & 8.07M & 371K\\
        \midrule
        \multirow{3}{*}{RealSR-canon~\cite{realsr}} 
        & PSNR($\uparrow$) & 26.32 & 27.34   & \textbf{27.74} & \textbf{27.74} & 27.40 & 27.34\\
        & SSIM($\uparrow$) & 0.6656 & 0.7789   & {0.7965} & 0.7963 &\textbf{0.7987} & 0.7902\\
        & LPIPS($\downarrow$) & 0.4997 & 0.4447  & 0.4350  & {0.4335} & 0.3069 & \textbf{0.2932}\\
        \midrule
        \multirow{3}{*}{RealSR-nikon~\cite{realsr}} 
        & PSNR($\uparrow$) & 26.10  & 27.00  & \textbf{27.50} & \textbf{27.50} & 26.35& 26.24\\
        & SSIM($\uparrow$) & 0.6356 & 0.7355  & {0.7613} & 0.7608 & \textbf{0.7654} & 0.7522\\
        & LPIPS($\downarrow$) & 0.4692 & 0.4486  & 0.4493  & 0.4480 & 0.3004 & \textbf{0.2963}\\
        \midrule
        \multirow{3}{*}{AIM2019-val~\cite{lugmayr2019aim}} 
        & PSNR($\uparrow$) & 23.34 & 23.95  & \textbf{24.22} & 24.18 & 23.76 & 23.91\\
        & SSIM($\uparrow$) & 0.5909 & 0.6811  & 0.6812 & 0.6786 & \textbf{0.6818} & 0.6668\\
        & LPIPS($\downarrow$) & 0.5080 & {0.5051} & 0.5100 & 0.5064 & \textbf{0.2715} & 0.2789\\
        \bottomrule
    \end{tabular}}
\end{table}

\begin{table*}[!hbp]
    \centering
    \caption{Ablation study on the effectiveness of different components of RCAB. The best results are highlighted in \textbf{bold}.}
    \resizebox{1\linewidth}{!}{
    \begin{tabular}{cccccccccccc}
        \toprule
        \multirow{2}{*}{CASG} & \multirow{2}{*}{Prompt}  & \multirow{2}{*}{ESA} & \multirow{2}{*}{ConvFFN} & \multirow{2}{*}{\#Param} & {Set5} & {Set14} & {BSD100} & {Urban100} & {Manga109}\\
         & & & & & PSNR/SSIM & PSNR/SSIM & PSNR/SSIM & PSNR/SSIM & PSNR/SSIM \\
        \midrule
        \ding{51} & \ding{55} & \ding{55}  & \ding{55}  & 305k &31.99/0.8929 & 	28.43/0.7775	 & 27.47/0.7341 	 & 25.66/0.7712 & 	29.89/0.9000  \\
         \ding{51} & \ding{51} & \ding{55}  & \ding{55}   &325k	 & 31.96/0.8925&	28.43/0.7777 & 	27.49/0.7342	 & 25.71/0.7717	 & 29.98/0.9002 \\
          \ding{51} & \ding{51} & \ding{51}  & \ding{55}  & 343k	&32.06/0.8939	&28.54/0.7803 &	27.52/0.7358	&25.87/0.7791	&30.22/0.9041 \\
           \ding{51} & \ding{51} & \ding{51}  & \ding{51}  & 371k & 	\textbf{32.08}/\textbf{0.8941}	& \textbf{28.55}/\textbf{0.7805} & 	\textbf{27.56}/\textbf{0.7370	}& \textbf{25.95}/\textbf{0.7810}	& \textbf{30.34}/\textbf{0.9056} \\
        \bottomrule
    \end{tabular}}
    \label{tab:ab2}
\end{table*}

\section{Ablation Study}
In this section, we conduct ablation studies to better understand and evaluate each component of the proposed CAMSR.

\subsection{Effectiveness of Aggregating Similar Content}
The core design of CA-SSM lies in grouping content-similar feature tokens and performing feature rearrangement to enhance modeling capability. To evaluate the effectiveness of our proposed non-causal Mamba-based model, we present a comparison of performance metrics between CASG and SGN in Table~\ref{tab:ab1}. During training, all other network components are kept unchanged, with only the feature rearrangement module being replaced. The quantitative results demonstrate that CASG achieves improvements in parameter efficiency, inference speed, and reconstruction performance. Specifically, it yields PSNR gains of 0.04dB on Set5 and 0.03dB on BSD100.

\begin{table}[!htbp]
    \centering
    \caption{Ablation study of different design schemes with feature rearrangement. The best results are highlighted in \textbf{bold}.}
    \resizebox{1\linewidth}{!}{
    \begin{tabular}{l|ccccccc}
        \toprule
        \multirow{2}{*}{Method} & \multirow{2}{*}{\#Params[K]} & \multirow{2}{*}{FLOPs[G]} & \multirow{2}{*}{Time[ms]} & Set5 & BSD100\\
         & & & & PSNR/SSIM & PSNR/SSIM \\
        \midrule
        SGN~\cite{guo2025mambairv2} & 345 & 20.6711 & 148 &31.94/0.8920 & 27.47/0.7347 \\
        CASG (ours) & 325 & 21.5414 & \textbf{145} & \textbf{31.98}/\textbf{0.8930} & \textbf{27.50}/\textbf{0.7354} \\
        \bottomrule
    \end{tabular}}
    \label{tab:ab1}
\end{table}

\subsection{Comparison of Different Fusion Methods in RCAB}

\begin{figure}[!htbp]
\centering
\includegraphics[width=3.3in]{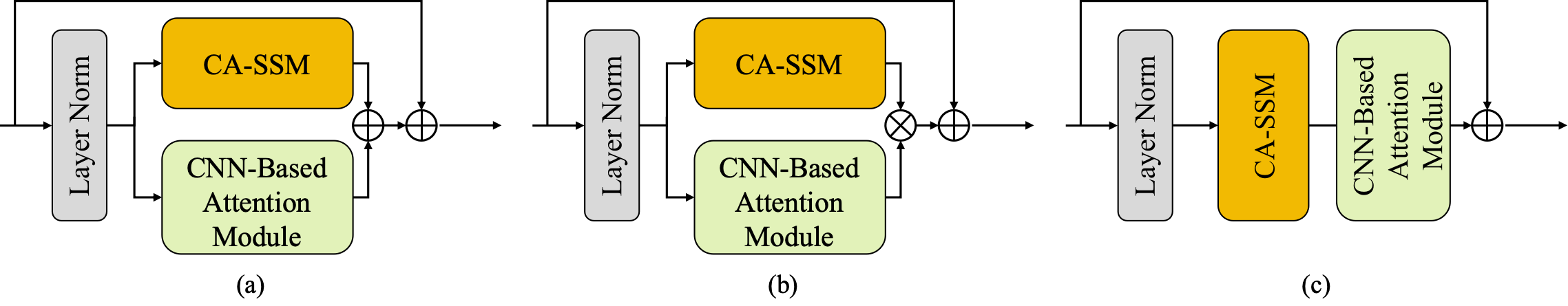}
\caption{(a), (b), and (c) represent different network designs in RCAB, respectively.}
\label{fig:ab1}
\end{figure}

To further enhance the model's spatial modeling capability, we introduce a CNN-based attention module that effectively captures spatial relationships within images, addressing the spatial perception limitations of the state space model. As illustrated in Figure~\ref{fig:ab1}, we design three different variants to analyze the impact of module placement and fusion strategy (addition vs. multiplication) on performance. As shown in Table\ref{tab:ab3}, appending the attention module after CA-SSM (Figure~\ref{fig:ab1}(c)) leads to notable performance gains, achieving approximately 0.1dB PSNR improvement on Urban100 and Manga109 compared to the designs in Figure~\ref{fig:ab1}(a) and (b).

\begin{table}[!htbp]
    \centering
    \caption{Ablation Study on fusion approach of CA-SSM and CNN-based attention module. The best results are highlighted in \textbf{bold}.}
    \resizebox{1\linewidth}{!}{
    \begin{tabular}{l|cccccccc}
        \toprule
        \multirow{2}{*}{Method} & \multirow{2}{*}{\#Params[K]} & \multirow{2}{*}{FLOPs[G]} & \multirow{2}{*}{Time[ms]} & \multirow{2}{*}{Max Memory[M]} & Urban100 & Manga109\\
         & & & & & PSNR/SSIM & PSNR/SSIM \\
        \midrule
        (a) & 350 &  22.7390 & 104 & 1038  &25.75 /0.7746&	30.05/0.9019 \\
        (b)& 350 & 22.7390& 104 & 1038 & 25.74/0.7743 &	30.05/0.9020 \\
        (c)& 350 & 22.7390& 104 & \textbf{978} & \textbf{25.84}/\textbf{0.7766} &	\textbf{30.15}/\textbf{0.9033}\\
        \bottomrule
    \end{tabular}}
    \label{tab:ab3}
\end{table}

\subsection{Effectiveness of Different Components in RCAB}

To validate the contribution of each component to the overall performance, we conduct a series of ablation experiments based on RCAB. As shown in Table~\ref{tab:ab2}, using CASG alone for feature rearrangement serves as the baseline. When introducing the learnable prompt matrix, we observe significant improvements in BSD100, Urban100, and Manga109, indicating that the prompt enhances the model’s ability to capture high-frequency details, rich textures, and complex structures. Adding the ESA further strengthens the spatial representation by focusing on key visual structures such as edges and textures. It leads to PSNR gains of around 0.1dB on Set5, Set14, and Urban100, and 0.24dB on Manga109. Finally, incorporating the ConvFFN module allows for local context modeling through nonlinear transformation and depthwise convolution, resulting in additional performance gains with a maximum PSNR improvement of up to 0.45dB.

\subsection{Research on Progressive Learning}
To refine the network's feature extraction capabilities, we employ a progressive learning strategy, dividing the entire network training process into two stages. The loss function for the first stage of training is L1 Loss (Eq.~\ref{eq:suppl_1}), and the image patch size is $64\times 64$. We conduct some observations on the selection of the loss function for the second stage and the impact of image patch size on model performance. As shown in Table~\ref{tab:suppl_1}, (a) denotes the use of L1 Loss and L2 Loss with a weight ratio of 1:1; (b) represents the use of L1 Loss and KL Loss, also with a weight ratio of 1:1; and (c) employs only L1 Loss. The quantitative results on the test datasets indicate that (c) achieves superior performance, demonstrating that L1 Loss is more effective at optimizing pixel-level errors. (d) further improves performance by increasing the image size, demonstrating that CAMSR can enhance its modeling capability for textures and structures by learning longer-range dependencies. Without altering other experimental parameters or hardware configurations, it can accommodate larger input image sizes, leveraging its advantage of low GPU memory consumption. This process increases training time but has no impact on FLOPs or inference time during inference.

\begin{equation} \label{eq:suppl_1}
\mathcal{L}_{1} = \frac{1}{N} \sum_{i=1}^{N} |I_{HR} - I_{SR}|,
\end{equation}

\begin{equation} \label{eq:suppl_2}
\mathcal{L}_{2} = \frac{1}{N} \sum_{i=1}^{N} (I_{HR} - I_{SR})^2,
\end{equation}

\begin{equation} \label{eq:suppl_3}
\mathcal{L}_{KL} = \sum_{i=1}^{N} p(y_i) \log \left( \frac{p(I_{HR})}{p(I_{SR})} \right),
\end{equation}
where $\mathcal{L}_{1}$, $\mathcal{L}_{2}$ and $\mathcal{L}_{KL}$ represent L1 Loss, L2 Loss and KL Loss, respectively. $I_{HR}$ is the high-resolution image, and $I_{SR}$ is the super-resolution reconstructed image.

\begin{table}[!htbp]
    \centering
    \caption{Ablation study of progressive training parameters. ``L1 Loss" refers to Mean Absolute Error (MAE) as the loss function, ``L2 Loss" refers to Mean Squared Error (MSE) as the loss function, and ``KL Loss" refers to Kullback-Leibler Divergence as the loss function. ``ratio" indicates the proportion of the loss function weight. The best results are highlighted in \textbf{bold}.}
    \resizebox{1\linewidth}{!}{
    \begin{tabular}{l|ccc|cccc}
        \toprule
       \multirow{2}{*}{exp.} & \multirow{2}{*}{L1 Loss} & \multirow{2}{*}{L2 Loss} & \multirow{2}{*}{KL Loss} & \multirow{2}{*}{ratio} & \multirow{2}{*}{img\_size}  & Set5 & Set14\\
       &  & & & & & PSNR/SSIM & PSNR/SSIM \\
        \midrule
    baseline & - & - & - & - & 64 & 32.12/0.8947	& 28.57/0.7815      \\
    (a) & \ding{51} & \ding{51} & \ding{55} & 1:1  &64 & 32.16/0.8952 &	28.59/0.7820  \\
    (b) & \ding{51} & \ding{55} & \ding{51} & 1:1  & 64& 32.16/0.8952 &	28.58/0.7819  \\
    (c) & \ding{51} & \ding{55} & \ding{55} & - & 64 & 32.17/0.8952 &	28.59/0.7819  \\
    (d) & \ding{51} & \ding{55} & \ding{55} & - & 80 & \textbf{32.22/0.8957} &	\textbf{28.61/0.7825}  \\
        \bottomrule
    \end{tabular}}
    \label{tab:suppl_1}
\end{table}

\subsection{Selection of Training Dataset}
Table~\ref{tab:suppl_2} demonstrates the impact of using different training datasets on model performance. Here, DIV2K contains 800 images while DF2K comprises 3450 images. From the table, we observe that employing DF2K effectively enhances model performance. This improvement is likely attributed to DF2K containing more complex high-frequency details (such as hair, fine textures, and irregular edges), which forces the network to learn more refined reconstruction capabilities.

\begin{table}[!htbp]
    \centering
    \caption{Quantitative comparison of different training datasets. The best results are highlighted in \textbf{bold}.}
    \resizebox{1\linewidth}{!}{
    \begin{tabular}{l|cccccc}
        \toprule
        \multirow{2}{*}{settings} & \multirow{2}{*}{\#Params[K]} & \multirow{2}{*}{img\_size} & Set5 & Set14\\
         & & & PSNR/SSIM & PSNR/SSIM \\
        \midrule
        DIV2K & 371 & 64 & 32.07/0.8942	& 28.50/0.7805  \\
        DF2K & 371 & 64 & \textbf{32.09/0.8943} &	\textbf{28.53/0.7808}  \\
        \bottomrule
    \end{tabular}}
    \label{tab:suppl_2}
\end{table}

\subsection{Research on Sequence Padding in CASG}
\begin{figure}[!htbp]
\centering
\includegraphics[width=2.5in]{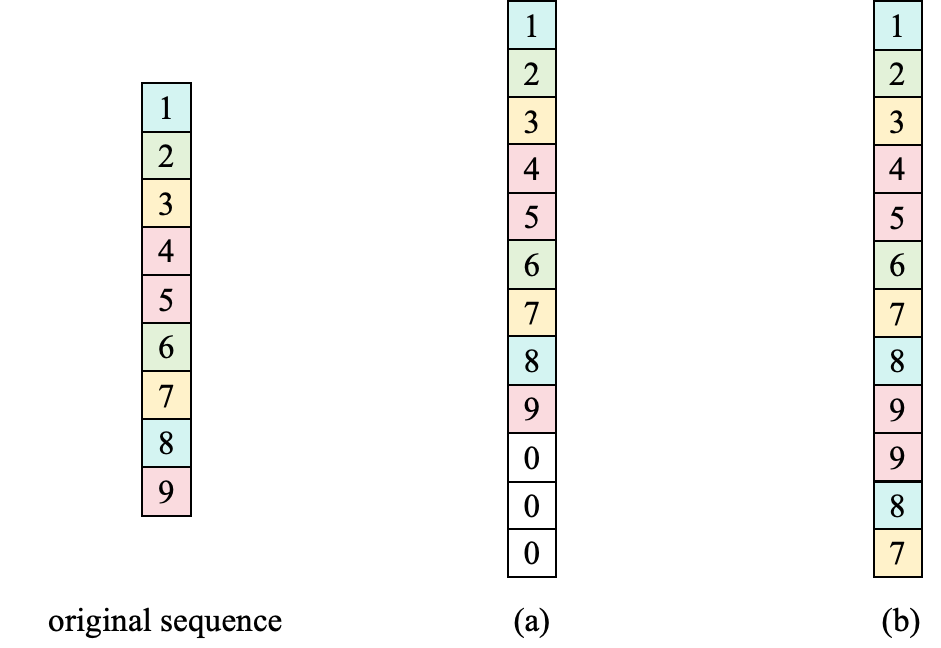}
\caption{Visualisation of the comparison between SGN and CASG effects.}
\label{fig:suppl_1}
\vspace{-2mm}
\end{figure}

In the design of CASG, since the number of cluster centers is fixed while the sequence length may not be divisible by it, padding is applied to the input sequence to ensure each cluster center is assigned a roughly equal number of feature points. As illustrated in Figure~\ref{fig:suppl_1}, (a) employs zero-padding, while (b) uses flipped mirror sequences from the tail as padding content. Quantitative results in Table~\ref{tab:suppl_3} demonstrate that the padding method in (b) effectively enhances model performance. This improvement is likely because zero-padding introduces outliers, causing cluster centers to bias toward zero vectors and disrupting the structure of the feature space. In contrast, the mirrored padding preserves statistical consistency with the original sequence, thereby reducing boundary effects during clustering.

\begin{table}[!htbp]
    \centering
    \caption{Quantitative comparison of different sequence padding methods. The best results are highlighted in \textbf{bold}.}
    \resizebox{1\linewidth}{!}{
    \begin{tabular}{l|cccccc}
        \toprule
        \multirow{2}{*}{exp.} & \multirow{2}{*}{\#Params[K]} & \multirow{2}{*}{img\_size} & Set5 & Set14\\
         & & & PSNR/SSIM & PSNR/SSIM \\
        \midrule
        (a) & 325 & 48 & 31.96/0.8924	& 28.40/0.7780 \\
        (b) & 325 & 48 & \textbf{31.97/0.8926}	& \textbf{28.43/0.7781}  \\
        
        \bottomrule
    \end{tabular}}
    \label{tab:suppl_3}
\end{table}

\subsection{Selection of clustering number $K$ and iteration number $T$}
In CASG, we set the number of iterations $T$ to 5, the number of cluster centers $K$ to 64, and the EMA decay $\alpha$ to 0.99. We conduct a series of quantitative analyses on the values of $K$ and $T$. As shown in Table~\ref{tab:suppl_casg}, when the number of iterations is fixed at $T=5$, the PSNR on Set5 and Set14 does not show a consistent increasing trend as $K$ increases. The optimal performance is achieved at $K=64$.
When the number of cluster centers is fixed at $K=64$, increasing the number of inner iterations $T$ does not bring significant performance improvements on Set5 and Set14. Increasing $K$ increases both the parameter count and computational complexity of the model, whereas increasing $T$ introduces no additional inference overhead. However, increasing $T$ during training does significantly increase the training time. Therefore, it is reasonable to set $K=64$ and $T=5$, respectively.

\begin{table}[!htbp]
    \centering
    \caption{Quantitative comparison of clustering number $K$ and iteration number $T$. The best results are highlighted in \textbf{bold}.}
    \resizebox{1\linewidth}{!}{
    \begin{tabular}{cc|ccccccc}
        \toprule
        \multirow{2}{*}{K} & \multirow{2}{*}{T} & \multirow{2}{*}{\#Params[K]} &\multirow{2}{*}{FLOPs[G]} & \multirow{2}{*}{img\_size} & Set5 & Set14\\
        & & & & & PSNR/SSIM & PSNR/SSIM \\
        \midrule
        16& 5 & 313 & 19.6 & 48 & 31.94/0.8920	& 28.41/0.7779  \\
        32& 5 & 317 & {20.3} & 48 & 31.96/0.8921 &	28.39/0.7777  \\
        64& 5 & 325 & {21.5} & 48 & 31.97/0.8926 &	\textbf{28.43/0.7781}  \\
        128& 5 & 342 & {24.1} & 48 & 31.91/0.8915 &	28.41/0.7781  \\
        64& 3 & 325 & {21.5} & 48 & 31.95/0.8921 &	28.40/0.7780  \\
        64& 7 & 325 & {21.5} & 48 & \textbf{31.99/0.8928} &	28.41/0.7781  \\
        \bottomrule
    \end{tabular}}
    \label{tab:suppl_casg}
\end{table}

\section{Conclusion}
To address the limitations of causal modeling in image super-resolution using Mamba, we propose a novel lightweight image super-resolution network called CAMSR. It models global information by promoting long-range pixel-to-pixel interactions through the Content-Aware State Space Model (CA-SSM). The key lies in the design of the Content-Aware Sequence Generator (CASG), which aggregates content-similar feature tokens and generates a reordered sequence.
Subsequently, ESA is used to model spatial relationships for the precise extraction of local contextual features, and ConvFFN enhances feature interactions along the channel dimension. 
Extensive experiments demonstrate that our method excels in texture reconstruction capability and efficiency, achieving state-of-the-art performance.

\bibliographystyle{IEEEtran}
\bibliography{camsr}

@inproceedings{realsr,
  title={Toward real-world single image super-resolution: A new benchmark and a new model},
  author={Cai, Jianrui and Zeng, Hui and Yong, Hongwei and Cao, Zisheng and Zhang, Lei},
  booktitle={Proceedings of the IEEE/CVF international conference on computer vision},
  pages={3086--3095},
  year={2019}
}

@inproceedings{realesrgan,
  title={Real-esrgan: Training real-world blind super-resolution with pure synthetic data},
  author={Wang, Xintao and Xie, Liangbin and Dong, Chao and Shan, Ying},
  booktitle={Proceedings of the IEEE/CVF international conference on computer vision},
  pages={1905--1914},
  year={2021}
}

@inproceedings{dasr,
  title={Efficient and degradation-adaptive network for real-world image super-resolution},
  author={Liang, Jie and Zeng, Hui and Zhang, Lei},
  booktitle={European Conference on Computer Vision},
  pages={574--591},
  year={2022},
  organization={Springer}
}

@inproceedings{kim2016accurate,
  title={Accurate image super-resolution using very deep convolutional networks},
  author={Kim, Jiwon and Kwon Lee, Jung and Mu Lee, Kyoung},
  booktitle={Proceedings of the IEEE/CVF Conference on Computer Vision and Pattern Recognition},
  pages= {1646--1654},
  year={2016}
}

@inproceedings{kim2016deeply,
  title={Deeply-Recursive Convolutional Network for Image Super-Resolution},
  author={Kim, Jiwon and Kwon Lee, Jung and Mu Lee, Kyoung},
  booktitle={Proceedings of the IEEE/CVF Conference on Computer Vision and Pattern Recognition},
  pages= {1637--1645},
  year={2016}
}

@inproceedings{lim2017enhanced,
  title={Enhanced deep residual networks for single image super-resolution},
  author={Lim, Bee and Son, Sanghyun and Kim, Heewon and Nah, Seungjun and Lee, Kyoung Mu},
  booktitle={Proceedings of the IEEE/CVF Conference on Computer Vision and Pattern Recognition Workshops},
  pages={1132-1140},
  year={2017}
}

@inproceedings{tong2017image,
  title={Image Super-Resolution Using Dense Skip Connections},
  author={Tong, Tong and Li, Gen and Liu, Xiejie and Gao, Qinquan},
  booktitle={Proceedings of the IEEE/CVF International Conference on Computer Vision},
  pages = {4799--4807},
  year={2017}
}

@inproceedings{tai2017memnet,
  title={MemNet: A Persistent Memory Network for Image Restoration},
  author={Tai, Ying and Yang, Jian and Liu, Xiaoming and Xu, Chunyan},
  booktitle={Proceedings of the IEEE International Conference on Computer Vision},
  pages={4549-4557},
  year={2017}
}

@inproceedings{rcan2018,
  title={Image super-resolution using very deep residual channel attention networks},
  author={Zhang, Yulun and Li, Kunpeng and Li, Kai and Wang, Lichen and Zhong, Bineng and Fu, Yun},
  booktitle={Proceedings of the European Conference on Computer Vision},
pages={1-16},
  year={2018}
}

@inproceedings{shi2016real,
  title={Real-time single image and video super-resolution using an efficient sub-pixel convolutional neural network},
  author={Shi, Wenzhe and Caballero, Jose and Husz{\'a}r, Ferenc and Totz, Johannes and Aitken, Andrew P and Bishop, Rob and Rueckert, Daniel and Wang, Zehan},
  booktitle={Proceedings of the IEEE/CVF Conference on Computer Vision and Pattern Recognition},
  pages={1874-1883},
  year={2016}
}

@inproceedings{lai2017deep,
  title={Deep Laplacian Pyramid Networks for Fast and Accurate Super-Resolution},
  author={Lai, Wei-Sheng and Huang, Jia-Bin and Ahuja, Narendra and Yang, Ming-Hsuan},
  booktitle={Proceedings of the IEEE/CVF Conference on Computer Vision and Pattern Recognition},
  pages = {624--632},
  year={2017}
}

@inproceedings{tai2017image,
  title={Image Super-Resolution via Deep Recursive Residual Network},
  author={Tai, Ying and Yang, Jian and Liu, Xiaoming},
  booktitle={ Proceedings of the IEEE/CVF Conference on Computer Vision and Pattern Recognition},
  pages={3147--3155},
  year={2017}
}

@article{dong2016image,
  author={Dong, Chao and Loy, Chen Change and He, Kaiming and Tang, Xiaoou},
  journal={IEEE Transactions on Pattern Analysis and Machine Intelligence}, 
  title={Image Super-Resolution Using Deep Convolutional Networks}, 
  year={2016},
  volume={38},
  number={2},
  pages={295-307}
}

@inproceedings{SRFBN-S2019,
  title={Feedback Network for Image Super-Resolution},
  author={Li, Zhen and Yang, Jinglei and Liu, Zheng and Yang, Xiaomin and Jeon, Gwanggil and Wu, Wei},
  booktitle={Proceedings of the IEEE/CVF Conference on Computer Vision and Pattern Recognition},
  pages ={3867--3876},
  year={2019}
}

@inproceedings{vaswani2017attention,
  title={Attention is all you need},
  author={Vaswani, Ashish and Shazeer, Noam and Parmar, Niki and Uszkoreit, Jakob and Jones, Llion and Gomez, Aidan N and Kaiser, {\L}ukasz and Polosukhin, Illia},
  booktitle={NeurIPS},
  year={2017}
}

@inproceedings{hui2019lightweight,
  title={Lightweight Image Super-Resolution with Information Multi-distillation Network},
  author={Hui, Zheng and Gao, Xinbo and Yang, Yunchu and Wang, Xiumei},
  booktitle={Proceedings of the 27th ACM International Conference on Multimedia},
  pages={2024--2032},
  year={2019}
}

@inproceedings{latticenet2020,
  title={LatticeNet: Towards Lightweight Image Super-resolution with Lattice Block},
  author={Luo, Xiaotong and Xie, Yuan and Zhang, Yulun and Qu, Yanyun and Li, Cuihua and Fu, Yun},
  booktitle={Proceedings of the European Conference on Computer Vision},
  pages={1--16},
  year={2020}
}

@inproceedings{CARN2018,
  title={Fast, accurate, and lightweight super-resolution with cascading residual network},
  author={Ahn, Namhyuk and Kang, Byungkon and Sohn, Kyung-Ah},
  booktitle={Proceedings of the European Conference on Computer Vision},
  pages={252--268},
  year={2018}
}

@inproceedings{IDN2018,
  title={Fast and accurate single image super-resolution via information distillation network},
  author={Hui, Zheng and Wang, Xiumei and Gao, Xinbo},
  booktitle={Proceedings of the IEEE/CVF conference on Computer Vision and Pattern Recognition},
  pages={723--731},
  year={2018}
}

@inproceedings{SMSR2021,
  title={Exploring Sparsity in Image Super-Resolution for Efficient Inference},
  author={Wang, Longguang and Dong, Xiaoyu and Wang, Yingqian and Ying, Xinyi and Lin, Zaiping and An, Wei and Guo, Yulan},
  booktitle={Proceedings of the IEEE/CVF Conference on Computer Vision and Pattern Recognition},
  pages={4917--4926},
  year={2021}
}

@article{luo2022lattice,
  title={Lattice Network for Lightweight Image Restoration},
  author={Luo, Xiaotong and Qu, Yanyun and Xie, Yuan and Zhang, Yulun and Li, Cuihua and Fu, Yun},
  journal={IEEE Transactions on Pattern Analysis and Machine Intelligence},
  year={2023},
  volume={45},
  number={4},
  pages={4826-4842}
}

@inproceedings{guo2024mambair,
  title={Mambair: A simple baseline for image restoration with state-space model},
  author={Guo, Hang and Li, Jinmin and Dai, Tao and Ouyang, Zhihao and Ren, Xudong and Xia, Shu-Tao},
  booktitle={Proceedings of the European Conference on Computer Vision},
  pages={222--241},
  year={2024}
}

@article{qiao2024hi,
  title={Hi-mamba: Hierarchical mamba for efficient image super-resolution},
  author={Qiao, Junbo and Liao, Jincheng and Li, Wei and Zhang, Yulun and Guo, Yong and Wen, Yi and Qiu, Zhangxizi and Xie, Jiao and Hu, Jie and Lin, Shaohui},
  journal={arXiv preprint arXiv:2410.10140},
  year={2024}
}

@article{shi2025vmambair,
  title={Vmambair: Visual state space model for image restoration},
  author={Shi, Yuan and Xia, Bin and Jin, Xiaoyu and Wang, Xing and Zhao, Tianyu and Xia, Xin and Xiao, Xuefeng and Yang, Wenming},
  journal={IEEE Transactions on Circuits and Systems for Video Technology},
  year={2025},
  volume={35},
  number={6},
  pages={5560-5574},
  publisher={IEEE}
}

@article{gu2023mamba,
  title={Mamba: Linear-time sequence modeling with selective state spaces},
  author={Gu, Albert and Dao, Tri},
  journal={arXiv preprint arXiv:2312.00752},
  year={2023}
}

@article{liu2024vmamba,
  title={Vmamba: Visual state space model},
  author={Liu, Yue and Tian, Yunjie and Zhao, Yuzhong and Yu, Hongtian and Xie, Lingxi and Wang, Yaowei and Ye, Qixiang and Jiao, Jianbin and Liu, Yunfan},
  journal={Advances in Neural Information Processing Systems},
  volume={37},
  pages={103031--103063},
  year={2024}
}

@inproceedings{huang2024localmamba,
  title={Localmamba: Visual state space model with windowed selective scan},
  author={Huang, Tao and Pei, Xiaohuan and You, Shan and Wang, Fei and Qian, Chen and Xu, Chang},
  booktitle={Proceedings of the European Conference on Computer Vision},
  pages={12--22},
  year={2024}
}

@article{yang2403plainmamba,
  title={Plainmamba: Improving non-hierarchical mamba in visual recognition. arXiv 2024},
  author={Yang, C and Chen, Z and Espinosa, M and Ericsson, L and Wang, Z and Liu, J and Crowley, EJ},
  journal={arXiv preprint arXiv:2403.17695},
  year={2024},
}

@article{patro2024simba,
  title={Simba: Simplified mamba-based architecture for vision and multivariate time series},
  author={Patro, Badri N and Agneeswaran, Vijay S},
  journal={arXiv preprint arXiv:2403.15360},
  year={2024}
}

@inproceedings{tang2024vmrnn,
  title={Vmrnn: Integrating vision mamba and lstm for efficient and accurate spatiotemporal forecasting},
  author={Tang, Yujin and Dong, Peijie and Tang, Zhenheng and Chu, Xiaowen and Liang, Junwei},
  booktitle={Proceedings of the IEEE/CVF Conference on Computer Vision and Pattern Recognition},
  pages={5663--5673},
  year={2024}
}

@article{wang2024globalmamba,
  title={GlobalMamba: Global Image Serialization for Vision Mamba},
  author={Wang, Chengkun and Zheng, Wenzhao and Zhou, Jie and Lu, Jiwen},
  journal={arXiv preprint arXiv:2410.10316},
  year={2024}
}

@inproceedings{guo2025mambairv2,
  title={Mambairv2: Attentive state space restoration},
  author={Guo, Hang and Guo, Yong and Zha, Yaohua and Zhang, Yulun and Li, Wenbo and Dai, Tao and Xia, Shu-Tao and Li, Yawei},
  booktitle={Proceedings of the Computer Vision and Pattern Recognition Conference},
  pages={28124--28133},
  year={2025}
}

@inproceedings{chen2023activating,
  title={Activating more pixels in image super-resolution transformer},
  author={Chen, Xiangyu and Wang, Xintao and Zhou, Jiantao and Qiao, Yu and Dong, Chao},
  booktitle={Proceedings of the IEEE/CVF conference on Computer Vision and Pattern Recognition},
  pages={22367--22377},
  year={2023}
}

@inproceedings{vim,
  title={Vision Mamba: Efficient Visual Representation Learning with Bidirectional State Space Model},
  author={Zhu, Lianghui and Liao, Bencheng and Zhang, Qian and Wang, Xinlong and Liu, Wenyu and Wang, Xinggang},
  booktitle={In Proceedings of the Forty-first International Conference on Machine Learning},
  pages = {62429--62442},
  year={2024}
}

@inproceedings{lam,
  title={Interpreting super-resolution networks with local attribution maps},
  author={Gu, Jinjin and Dong, Chao},
  booktitle={Proceedings of the IEEE/CVF conference on computer vision and pattern recognition},
  pages={9199--9208},
  year={2021}
}

@inproceedings{liang2021swinir,
  title={Swinir: Image restoration using swin transformer},
  author={Liang, Jingyun and Cao, Jiezhang and Sun, Guolei and Zhang, Kai and Van Gool, Luc and Timofte, Radu},
  booktitle={Proceedings of the IEEE/CVF international conference on computer vision},
  pages={1833--1844},
  year={2021}
}

@inproceedings{liu2025catanet,
  title={CATANet: Efficient Content-Aware Token Aggregation for Lightweight Image Super-Resolution},
  author={Liu, Xin and Liu, Jie and Tang, Jie and Wu, Gangshan},
  booktitle={Proceedings of the Computer Vision and Pattern Recognition Conference},
  pages={17902--17912},
  year={2025}
}

@inproceedings{dong2014learning,
  title={Learning a deep convolutional network for image super-resolution},
  author={Dong, Chao and Loy, Chen Change and He, Kaiming and Tang, Xiaoou},
  booktitle={Proceedings of the European Conference on Computer Vision},
  pages={184--199},
  year={2014},
  organization={Springer}
}

@inproceedings{dong2016accelerating,
  title={Accelerating the super-resolution convolutional neural network},
  author={Dong, Chao and Loy, Chen Change and Tang, Xiaoou},
  booktitle={Proceedings of the European Conference on Computer Vision},
  pages={391--407},
  year={2016}
}

@inproceedings{zhang2018image,
  title={Image super-resolution using very deep residual channel attention networks},
  author={Zhang, Yulun and Li, Kunpeng and Li, Kai and Wang, Lichen and Zhong, Bineng and Fu, Yun},
  booktitle={Proceedings of the European Conference on Computer Vision},
  pages={286--301},
  year={2018}
}

@inproceedings{zhang2019ranksrgan,
  title={Ranksrgan: Generative adversarial networks with ranker for image super-resolution},
  author={Zhang, Wenlong and Liu, Yihao and Dong, Chao and Qiao, Yu},
  booktitle={Proceedings of the IEEE/CVF international conference on computer vision},
  pages={3096--3105},
  year={2019}
}

@article{zhang2021ranksrgan,
  title={Ranksrgan: Super resolution generative adversarial networks with learning to rank},
  author={Zhang, Wenlong and Liu, Yihao and Dong, Chao and Qiao, Yu},
  journal={IEEE Transactions on Pattern Analysis and Machine Intelligence},
  volume={44},
  number={10},
  pages={7149--7166},
  year={2021},
  publisher={IEEE}
}

@article{tgsr,
  title={Real-world image super-resolution as multi-task learning},
  author={Zhang, Wenlong and Li, Xiaohui and Shi, Guangyuan and Chen, Xiangyu and Qiao, Yu and Zhang, Xiaoyun and Wu, Xiao-Ming and Dong, Chao},
  journal={Advances in Neural Information Processing Systems},
  volume={36},
  year={2024}
}

@article{zhang2023seal,
  title={Seal: A framework for systematic evaluation of real-world super-resolution},
  author={Zhang, Wenlong and Li, Xiaohui and Chen, Xiangyu and Qiao, Yu and Wu, Xiao-Ming and Dong, Chao},
  journal={Proceedings of the International Conference on Learning Representations},
  pages     = {1--22},
  year={2023}
}

@article{chen2023hat,
  title={Hat: Hybrid attention transformer for image restoration},
  author={Chen, Xiangyu and Wang, Xintao and Zhang, Wenlong and Kong, Xiangtao and Qiao, Yu and Zhou, Jiantao and Dong, Chao},
  journal={arXiv preprint arXiv:2309.05239},
  year={2023}
}

@article{cao2025hasn,
  title={HASN: hybrid attention separable network for efficient image super-resolution},
  author={Cao, Weifeng and Lei, Xiaoyan and Shi, Jun and Liang, Wanyong and Liu, Jie and Bai, Zongfei},
  journal={The Visual Computer},
  volume={41},
  number={5},
  pages={3423--3435},
  year={2025},
  publisher={Springer}
}

@inproceedings{lei2024dvmsr,
  title={Dvmsr: Distillated vision mamba for efficient super-resolution},
  author={Lei, Xiaoyan and Zhang, Wenlong and Cao, Weifeng},
  booktitle={Proceedings of the IEEE/CVF Conference on Computer Vision and Pattern Recognition Workshops},
  pages={6536--6546},
  year={2024}
}

@inproceedings{div2k,
  title={Ntire 2017 challenge on single image super-resolution: Methods and results},
  author={Timofte, Radu and Agustsson, Eirikur and Van Gool, Luc and Yang, Ming-Hsuan and Zhang, Lei},
  booktitle={Proceedings of the IEEE conference on computer vision and pattern recognition workshops},
  pages={114--125},
  year={2017}
}

@inproceedings{Set5,
        title={Low-Complexity Single-Image Super-Resolution based on Nonnegative Neighbor Embedding},
        author={Marco Bevilacqua and Aline Roumy and Christine Guillemot and Marie-line Alberi Morel},
	year={2012},
	pages={135.1--135.10},
	booktitle={Proceedings of the British Machine Vision Conference}
}

@inproceedings{Set14,
    author    = {Roman Zeyde and
        Michael Elad and
            Matan Protter},
    title     = {On Single Image Scale-Up Using Sparse-Representations},
    booktitle = {Curves and Surfaces},
    series    = {Lecture Notes in Computer Science},
    volume    = {6920},
    pages     = {711--730},
    publisher = {Springer},
    year      = {2010}
}

@inproceedings{B100,
    author    = {David R. Martin and
        Charless C. Fowlkes and
            Doron Tal and
            Jitendra Malik},
    title     = {A Database of Human Segmented Natural Images and its Application to
        Evaluating Segmentation Algorithms and Measuring Ecological Statistics},
    booktitle = {Proceedings of the IEEE International Conference on Computer Vision},
    pages     = {416--423},
    year      = {2001}
}

@inproceedings{Urban100,
    author    = {Jia{-}Bin Huang and
        Abhishek Singh and
            Narendra Ahuja},
    title     = {Single image super-resolution from transformed self-exemplars},
    booktitle = {Proceedings of the IEEE/CVF conference on Computer Vision and Pattern Recognition},
    pages     = {5197--5206},
    year      = {2015}
}

@article{Manga109,
  author    = {Yusuke Matsui and
               Kota Ito and
               Yuji Aramaki and
               Azuma Fujimoto and
               Toru Ogawa and
               Toshihiko Yamasaki and
               Kiyoharu Aizawa},
  title     = {Sketch-based manga retrieval using manga109 dataset},
  journal   = {Multimedia Tools Appl.},
  volume    = {76},
  number    = {20},
  pages     = {21811--21838},
  year      = {2017}
}

@inproceedings{sun2023hybrid,
  title={Hybrid pixel-unshuffled network for lightweight image super-resolution},
  author={Sun, Bin and Zhang, Yulun and Jiang, Songyao and Fu, Yun},
  booktitle={Proceedings of the AAAI conference on Artificial Intelligence},
  volume={37},
  number={2},
  pages={2375--2383},
  year={2023}
}

@inproceedings{kong2022residual,
  title={Residual local feature network for efficient super-resolution},
  author={Kong, Fangyuan and Li, Mingxi and Liu, Songwei and Liu, Ding and He, Jingwen and Bai, Yang and Chen, Fangmin and Fu, Lean},
  booktitle={Proceedings of the IEEE/CVF conference on computer vision and pattern recognition},
  pages={766--776},
  year={2022}
}

@inproceedings{wang2021real,
  title={Real-esrgan: Training real-world blind super-resolution with pure synthetic data},
  author={Wang, Xintao and Xie, Liangbin and Dong, Chao and Shan, Ying},
  booktitle={Proceedings of the IEEE/CVF International Conference on Computer Vision},
  pages={1905--1914},
  year={2021}
}

@article{cao2025leveraging,
  title={Leveraging more information for blind stereo super-resolution via large-window cross-attention},
  author={Cao, Weifeng and Lei, Xiaoyan and Jiang, Yong and Bai, Zongfei and Qian, Xiaoliang},
  journal={Applied Soft Computing},
  volume={168},
  pages={112492},
  year={2025},
  publisher={Elsevier}
}

@inproceedings{zhang2021designing,
  title={Designing a practical degradation model for deep blind image super-resolution},
  author={Zhang, Kai and Liang, Jingyun and Van Gool, Luc and Timofte, Radu},
  booktitle={Proceedings of the IEEE/CVF International Conference on Computer Vision},
  pages={4791--4800},
  year={2021}
}

@inproceedings{liu2023coarse,
  title={From coarse to fine: Hierarchical pixel integration for lightweight image super-resolution},
  author={Liu, Jie and Chen, Chao and Tang, Jie and Wu, Gangshan},
  booktitle={Proceedings of the AAAI Conference on Artificial Intelligence},
  volume={37},
  number={2},
  pages={1666--1674},
  year={2023}
}

@inproceedings{yu2023dipnet,
  title={Dipnet: Efficiency distillation and iterative pruning for image super-resolution},
  author={Yu, Lei and Li, Xinpeng and Li, Youwei and Jiang, Ting and Wu, Qi and Fan, Haoqiang and Liu, Shuaicheng},
  booktitle={Proceedings of the IEEE/CVF conference on Computer Vision and Pattern Recognition Workshops},
  pages={1692--1701},
  year={2023}
}

@inproceedings{2023ntire,
  title={NTIRE 2023 challenge on efficient super-resolution: Methods and results},
  author={Li, Yawei and Zhang, Yulun and Timofte, Radu and Van Gool, Luc and Yu, Lei and Li, Youwei and Li, Xinpeng and Jiang, Ting and Wu, Qi and Han, Mingyan and others},
  booktitle={Proceedings of the IEEE/CVF Conference on Computer Vision and Pattern Recognition},
  pages={1921--1959},
  year={2023}
}

@inproceedings{ren2024ninth,
  title={The ninth NTIRE 2024 efficient super-resolution challenge report},
  author={Ren, Bin and Li, Yawei and Mehta, Nancy and Timofte, Radu and Yu, Hongyuan and Wan, Cheng and Hong, Yuxin and Han, Bingnan and Wu, Zhuoyuan and Zou, Yajun and others},
  booktitle={Proceedings of the IEEE/CVF Conference on Computer Vision and Pattern Recognition},
  pages={6595--6631},
  year={2024}
}

@inproceedings{li2020dhp,
  title={Dhp: Differentiable meta pruning via hypernetworks},
  author={Li, Yawei and Gu, Shuhang and Zhang, Kai and Van Gool, Luc and Timofte, Radu},
  booktitle={Proceedings of the European conference on computer vision},
  pages={608--624},
  year={2020}
}

@article{urumbekov2025contrast,
  title={Contrast: A Hybrid Architecture of Transformers and State Space Models for Low-Level Vision},
  author={Urumbekov, Aman and Chen, Zheng},
  journal={arXiv preprint arXiv:2501.13353},
  year={2025}
}

@inproceedings{zou2024freqmamba,
  title={Freqmamba: Viewing mamba from a frequency perspective for image deraining},
  author={Zou, Zhen and Yu, Hu and Huang, Jie and Zhao, Feng},
  booktitle={Proceedings of the 32nd ACM international conference on multimedia},
  pages={1905--1914},
  year={2024}
}

@inproceedings{lu2022tssr,
  author       = {Lu, Zheng and Li, Jianzhuang and Liu, Hongwei and Huang, Chao and Zhang, Liang and Zeng, Tao},
  title        = {Transformer for Single Image Super-Resolution},
  booktitle    = {Proceedings of the IEEE/CVF Conference on Computer Vision and Pattern Recognition},
  year         = {2022},
  pages        = {457--466}
}

@inproceedings{zhang2022elan,
  author    = {Zhang, Xiaohan and Zeng, Hongwei and Guo, Shiqi and Zhang, Lei},
  title     = {Efficient Long-Range Attention Network for Image Super-Resolution},
  booktitle = {Proceedings of the European Conference on Computer Vision},
  pages     = {649--667},
  year      = {2022}
}

@inproceedings{zhou2023srformer,
  author       = {Zhou, Yong and Li, Zian and Guo, Chang Liu and Bai, Song and Cheng, Ming-Ming and Hou, Qi},
  title        = {SRFormer: Permuted Self-Attention for Single Image Super-Resolution},
  booktitle    = {Proceedings of the IEEE/CVF International Conference on Computer Vision},
  year         = {2023},
  pages        = {12780--12791}
}

@article{dosovitskiy2020image,
  title={An image is worth 16x16 words: Transformers for image recognition at scale},
  author={Dosovitskiy, Alexey and Beyer, Lucas and Kolesnikov, Alexander and Weissenborn, Dirk and Zhai, Xiaohua and Unterthiner, Thomas and Dehghani, Mostafa and Minderer, Matthias and Heigold, Georg and Gelly, Sylvain and others},
  journal={arXiv preprint arXiv:2010.11929},
  year={2020}
}

@ARTICLE{9966659,
  author={Mehta, Nancy and Murala, Subrahmanyam},
  journal={IEEE Transactions on Artificial Intelligence}, 
  title={Image Super-Resolution With Content-Aware Feature Processing}, 
  year={2024},
  volume={5},
  number={1},
  pages={179-191},
  doi={10.1109/TAI.2022.3225784}}

@inproceedings{lugmayr2019aim,
  title={Aim 2019 challenge on real-world image super-resolution: Methods and results},
  author={Lugmayr, Andreas and Danelljan, Martin and Timofte, Radu and Fritsche, Manuel and Gu, Shuhang and Purohit, Kuldeep and Kandula, Praveen and Suin, Maitreya and AN, Rajagoapalan and Joon, Nam Hyung and others},
  booktitle={2019 IEEE/CVF International Conference on Computer Vision Workshop (ICCVW)},
  pages={3575--3583},
  year={2019},
  organization={IEEE}
}

@inproceedings{liu2020residual,
  title={Residual feature distillation network for lightweight image super-resolution},
  author={Liu, Jie and Tang, Jie and Wu, Gangshan},
  booktitle={European conference on computer vision},
  pages={41--55},
  year={2020},
  organization={Springer}
}

\end{document}